\documentclass[letterpaper]{article} 
\usepackage{aaai2027}  
\usepackage[hyphens]{url}  
\usepackage{graphicx} 
\usepackage{natbib}  
\usepackage{caption} 
\usepackage{algorithm}
\usepackage{algorithmic}
\usepackage{booktabs, multirow}
\usepackage{amsmath}
\usepackage{amssymb}
\usepackage{tabularx}
\usepackage{makecell}
\usepackage{newfloat}
\usepackage{listings}
\DeclareCaptionStyle{ruled}{labelfont=normalfont,labelsep=colon,strut=off} 
\floatstyle{ruled}
\newfloat{listing}{tb}{lst}{}
\floatname{listing}{Listing}

\usepackage{booktabs}

\title{FBD-CLIP: Discriminative Alignment via Foreground-Background Collaborative Decomposition for Long-Text CLIP Fine-Tuning}
\author{
    Yiyang Yao, Shanglin Liu, Xianghui Zeng, Jinyi Li, Tian Tian, Xuyi He, \\ Haolin Ye,  Yuchan Jie, Jianming Lv\corresponding
}
\affiliations{
    South China University of Technology\\

    yiyang.yao.scut@gmail.com, jmlv@scut.edu.cn
}

\begin{document}

\maketitle

\begin{abstract}
Contrastive Language-Image Pre-training (CLIP) struggles with long-text scenarios where captions are dense and structured—a limitation stemming from its predominantly short-caption training. Inspired by the \textit{figure-ground segregation} principle in human visual perception, we propose FBD-CLIP, a fine-tuning framework that explicitly separates foreground and background to enhance structured representation of dense visual scenes. FBD-CLIP first performs collaborative decomposition on both visual and textual modalities to construct foreground and background training views, then aligns them through a discriminative objective: view-wise contrastive losses align the two modalities within each view, while cross-view suppression keeps foreground and background distinguishable without losing their correlation. Extensive experiments show that FBD-CLIP achieves state-of-the-art performance on long-text retrieval without sacrificing short-caption capability. Moreover, our discriminative alignment strategy can be integrated into existing CLIP fine-tuning frameworks in a plug-and-play manner, consistently boosting their performance without additional inference cost. The code is available at \url{https://github.com/csyiyangyao/FBD-CLIP}.
\end{abstract}


\section{Introduction}
CLIP~\cite{radford2021learning} aligns images and texts in a shared embedding space and has become a widely used backbone for vision-language representation learning~\cite{scotti2023reconstructing,sun2024alpha,yu2025ranking,jie2025fs,yao2026aspectclipoptimizingcliprepresentation}. However, CLIP is trained predominantly on short captions, which biases it toward coarse alignment and limits its effectiveness in long-text scenarios where captions contain rich, structured, and highly detailed information.

Existing studies address CLIP's text-length limitation through positional embedding extensions: Long-CLIP~\cite{zhang2024long} interpolates absolute embeddings to 248 tokens and uses PCA for global alignment, while TULIP~\cite{najdenkoska2025tuliptokenlengthupgradedclip} adopts rotary relative encodings to support arbitrary-length inputs. Yet the difficulty is structural, not merely about token length. Both images and long captions are information-dense; compressing each into a single global vector inevitably loses the internal structure needed for fine-grained correspondence between visual regions and textual descriptions. Subsequent approaches seek to recover this structure through token aggregation~\cite{asokan2025finelip}, modular masking~\cite{xie2025smartclip}, global-local matching~\cite{choi2025goal}, structural cues~\cite{ruan2026structxlip}, caption augmentations~\cite{lavoie2026clip}, or hierarchical decomposition~\cite{wu2026himo}.

\begin{figure}[!t]
\centering
\includegraphics[width=\linewidth]{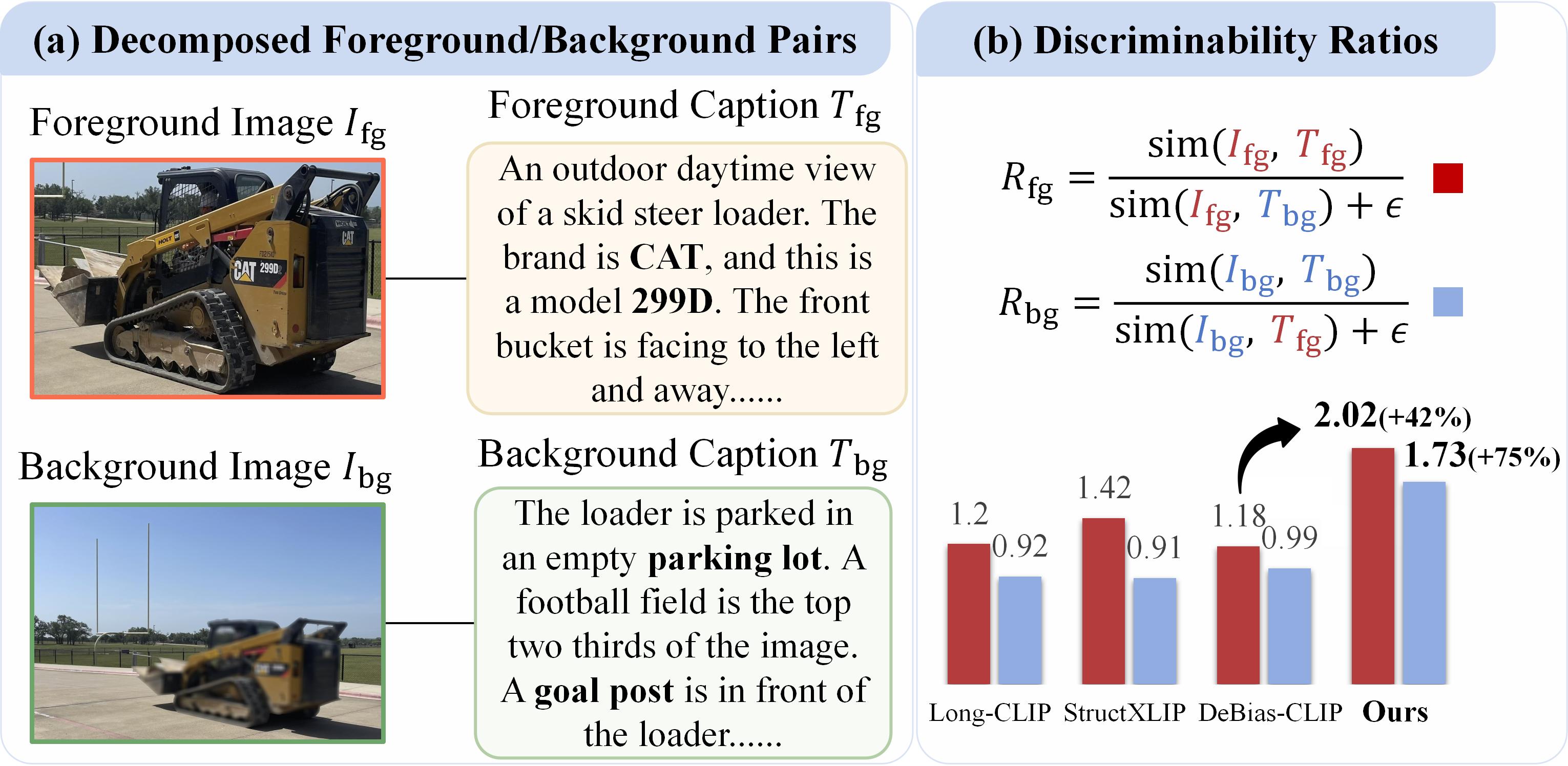}
\caption{
(a) An example of decomposed training views. 
(b) Foreground and background discriminability ratios on DOCCI. FBD-CLIP achieves substantially higher $R_{\mathrm{fg}}$ and $R_{\mathrm{bg}}$ than the compared long-text CLIP methods.
}
\label{fig:1}
\end{figure}

We propose FBD-CLIP, a \textbf{F}oreground-\textbf{B}ackground \textbf{D}ecomposition and alignment approach that closely mirrors the inherent structure of human visual perception. Cognitive neuroscience shows that the human visual system automatically parses visual input into foreground objects (figures) and background context (ground)---a fundamental process known as \textit{figure-ground segregation}~\cite{lamme1995segragation,DIMICCOLI2016308}. Neurophysiology further reveals that foreground and background are processed through distinct neural mechanisms, jointly contributing to scene understanding in both early and late phases of visual processing~\cite{10460509,SHISHIKURA2025106821,xin_central_2025}. Inspired by this biological principle, FBD-CLIP decomposes image-caption pairs into three aligned training views—original, foreground, and background—and aligns the two modalities within each view through a discriminative objective that keeps foreground and background correlated yet distinct.

Specifically, FBD-CLIP first employs collaborative decomposition to construct augmented training views: on the visual side, RMBG2.0~\cite{BiRefNet} produces a binary foreground mask from the original image, which is then used to construct the foreground view via cropping and the background view via foreground-region blurring; on the textual side, Qwen3.5~\cite{qwen3.5} partitions the original caption into foreground and background descriptions conditioned on the decomposed images. These views are then processed by shared CLIP encoders and aligned via a discriminative objective with two complementary purposes: \textbf{strengthening matched associations} and \textbf{regularizing mismatched views}. For matched associations, we apply view-wise contrastive losses that independently align the original image with the full caption, the foreground image with its description, and the background image with its description—ensuring each visual view is reliably grounded in its corresponding text. For mismatched regularization, we observe that foreground and background from the same scene should be semantically correlated yet discriminative. We therefore introduce a cross-view suppression that penalizes excessive similarity between mismatched pairs (\textit{e.g.,} foreground image against background text) only when it exceeds a tolerance margin, rather than forcing them to be completely dissimilar. Together, these two components constitute our discriminative alignment strategy: the model learns to preserve what is relevant while suppressing what is confusable.

In contrast to prior approaches that seek to recover structure via local cues or textual hierarchies, FBD-CLIP operates at a coarser, more fundamental level—the figure-ground distinction rooted in human visual perception. We illustrate decomposed pairs in Fig.~\ref{fig:1}(a), and quantify foreground-background discriminability in Fig.~\ref{fig:1}(b) using two diagnostic ratios that measure whether each visual component preferentially matches its corresponding text over the opposite one. Existing long-text CLIP methods exhibit limited foreground-background discriminability—their ratios hover near or below one—whereas FBD-CLIP achieves substantially higher ratios, outperforming the strongest baseline by 42\% and 75\% on the two metrics, respectively. This diagnostic evidence, together with extensive experiments on cross-modal retrieval benchmarks, supports our core observation: decomposing and aligning foreground and background improves scene understanding at a finer granularity. Moreover, this strategy is not tied to a specific architecture: we show its plug-and-play compatibility with existing methods, consistently improving their retrieval performance without inference overhead.

Our contributions are summarized as follows:
\begin{itemize}
    \item Inspired by the \textit{figure-ground segregation} principle in human visual perception, we propose collaborative decomposition that explicitly separates dense image-caption scenes into original, foreground, and background views.
    \item We propose a discriminative alignment objective that strengthens matched associations via view-wise contrastive losses, while regularizing mismatched views through a cross-view suppression that preserves natural correlation without compromising discriminability.
    \item FBD-CLIP serves as a plug-and-play enhancement for existing CLIP fine-tuning frameworks, consistently improving their performance, while also achieving state-of-the-art retrieval results on long-text benchmarks.
\end{itemize}

\section{Related Work}
\subsection{Enhancing CLIP for Long Captions}
To overcome the short-caption limit of CLIP's representation space, recent work has explored fine‑tuning strategies to improve long‑text understanding. Long‑CLIP~\cite{zhang2024long} and TULIP~\cite{najdenkoska2025tuliptokenlengthupgradedclip} extend the token capacity by modifying positional embeddings via interpolation or rotary relative encodings. Subsequent methods further enhance fine‑grained alignment through diverse mechanisms: token‑level aggregation and triplet loss~\cite{asokan2025finelip}, modular masking guided by identifiability theory~\cite{xie2025smartclip}, global‑local matching with SAM‑based segmentation~\cite{choi2025goal}, in‑batch PCA and monotonicity‑aware contrastive loss~\cite{wu2026himo}, structural cue extraction from edge maps~\cite{ruan2026structxlip}, and caption‑level augmentations to reduce early‑token bias~\cite{lavoie2026clip}. 
Collectively, these approaches have substantially advanced dense‑caption retrieval. Nevertheless, they all treat foreground and background as an undifferentiated whole, failing to exploit the inherent structure of natural scenes. 

\subsection{Foreground-Background Separation}
Cognitive neuroscience has established that the human visual system parses scenes into foreground and background—a process known as \textit{figure-ground segregation}~\cite{lamme1995segragation,DIMICCOLI2016308,10460509}. Neurophysiological studies suggest a functional division across visual areas: V1 primarily encodes foreground figures through contextual modulation~\cite{doi:10.1126/sciadv.add2498}, while V4 integrates local contour features and contributes to background representation~\cite{SHISHIKURA2025106821}, with feedback from V4 to V1 modulating both signals to achieve coherent figure-ground segregation~\cite{jeurissen_border-ownership_2024,xin_central_2025}. Several recent works have explored foreground-background separation in VLMs for specific downstream tasks. FB-CLIP~\cite{hu2026fb} employs multi-view soft separation and background suppression to isolate anomalous foreground signals for zero-shot anomaly detection. BAP~\cite{zaazou2026birdsfeatherflocktogether} leverages the linear additivity of VLM embeddings to discard background information and achieve background-invariant representations for robust classification. FoBoR~\cite{li2026enhancingfewshotoutofdistributiondetection} refines foreground-background decomposition for few-shot out-of-distribution detection, introducing adaptive background suppression based on patch-level correlation and confusable foreground rectification to mitigate semantic confusion. However, these methods are task-specific and treat background as a nuisance to be removed or suppressed. Our FBD-CLIP instead collaboratively decomposes and discriminatively aligns foreground and background as correlated yet distinct components for general vision-language tasks.

\begin{figure*}[t]
\centering
\includegraphics[width=\textwidth]{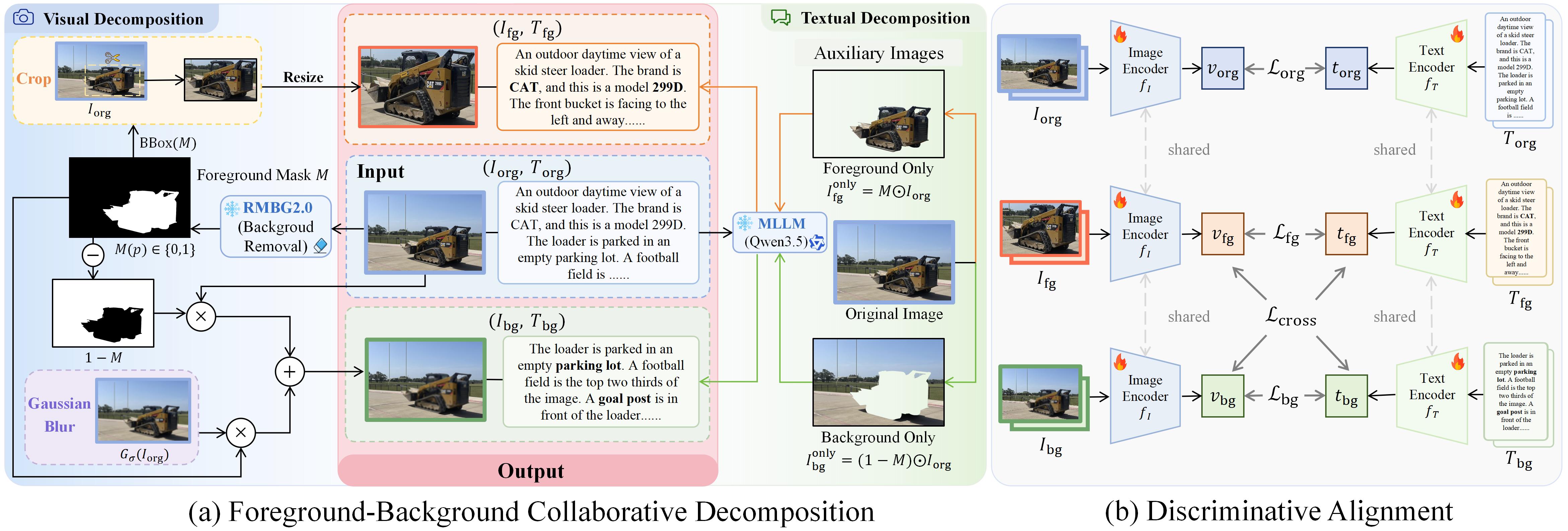}
\caption{Overview of FBD-CLIP.
(a) Collaborative decomposition constructs
view-level supervision. Foreground and background visual views are obtained through foreground cropping and foreground-region blurring, while an MLLM takes the auxiliary images as conditioning input to partition the long caption into foreground and background textual supervision.
(b) The original, foreground, and background pairs are aligned by shared CLIP encoders through view-wise contrastive learning. Cross-view suppression further constrains excessive similarity between mismatched components from the same sample.
}
\label{fig:2}
\end{figure*}

\section{Method}

\subsection{Preliminaries and Overview}

Let
\(
\mathcal{D}=\{(I^{(i)},T^{(i)})\}_{i=1}^{N}
\)
denote a long-caption image-text dataset, where \(I^{(i)}\) and
\(T^{(i)}\) are the image and dense caption of the \(i\)-th sample.
A CLIP-style model consists of an image encoder \(f_I(\cdot)\) and a
text encoder \(f_T(\cdot)\), which project images and texts into a
shared embedding space.

As illustrated in Fig.~\ref{fig:2}, FBD-CLIP consists of two stages. First, the collaborative decomposition module constructs three aligned training views from each image-caption pair, as shown in Fig.~\ref{fig:2}(a). These views are then processed by shared CLIP encoders and aligned through a discriminative objective, as shown in Fig.~\ref{fig:2}(b). We detail each of these components in the following sections.

\subsection{Collaborative Decomposition}

Fig.~\ref{fig:2}(a) illustrates the collaborative decomposition that constructs three aligned training views from each image-caption pair. We first perform visual decomposition and then use the decomposed images to guide the textual partitioning. All operations are performed offline before fine-tuning.

\subsubsection{Visual decomposition}
Given an original image \(I_{\mathrm{org}}\), we use
RMBG2.0~\cite{BiRefNet} to obtain a binary foreground mask:
\begin{equation}
M=\mathrm{RMBG}(I_{\mathrm{org}}),
\quad
M(p)\in\{0,1\},
\end{equation}
where \(M(p)=1\) indicates pixel \(p\) belongs to the foreground.

As shown on the left of Fig.~\ref{fig:2}(a), the foreground view is obtained by cropping the minimum bounding box of $M$ and resizing to the same spatial dimensions as $I_{\mathrm{org}}$:
\begin{equation}
I_{\mathrm{fg}}
=
\mathrm{Resize}
\left(
\mathrm{Crop}
\left(
I_{\mathrm{org}},
\mathrm{BBox}(M)
\right)
\right).
\end{equation}
This preserves the fine-grained appearance of the foreground while removing most of the surrounding context.

For the background view, we retain the original background
and replace the foreground region with its Gaussian-blurred content:
\begin{equation}
I_{\mathrm{bg}}
=
(1-M)\odot I_{\mathrm{org}}
+
M\odot G_{\sigma}(I_{\mathrm{org}}),
\end{equation}
where \(G_{\sigma}(\cdot)\) is Gaussian blur with standard
deviation \(\sigma\), and \(\odot\) denotes element-wise
multiplication. Compared to hard masking that completely removes foreground, foreground-region
blurring suppresses fine-grained object identity while preserving coarse spatial occupancy, low-level image statistics, and a more natural visual structure.

\subsubsection{Textual decomposition}
The textual decomposition is conditioned on the visual side.
As shown on the right of Fig.~\ref{fig:2}(a), we construct two
auxiliary images:
\begin{equation}
I_{\mathrm{fg}}^{\mathrm{only}}
=
M\odot I_{\mathrm{org}},
\quad
I_{\mathrm{bg}}^{\mathrm{only}}
=
(1-M)\odot I_{\mathrm{org}}.
\end{equation}
The former retains only the foreground region, and the latter
retains only the background region. These auxiliary images are derived from the same mask $M$ as the visual views \(I_{\mathrm{fg}}\) and \(I_{\mathrm{bg}}\), but are used specifically to guide the textual partitioning. 

We provide the two auxiliary images and the
original caption to Qwen3.5-122B-A10B~\cite{qwen3.5}:
\begin{equation}
\begin{aligned}
T_{\mathrm{fg}},T_{\mathrm{bg}}
=
\mathrm{Qwen}
\big(
I_{\mathrm{fg}}^{\mathrm{only}},
I_{\mathrm{bg}}^{\mathrm{only}},
T_{\mathrm{org}}
\big).
\end{aligned}
\end{equation}
The model partitions the original caption into foreground
description \(T_{\mathrm{fg}}\) and background description
\(T_{\mathrm{bg}}\). The prompt constrains the model to only use
information present in the original caption without introducing new content. The complete prompt is provided in the supplementary material.

Each training sample yields three aligned pairs: 
$(I_{\mathrm{org}},T_{\mathrm{org}})$, $(I_{\mathrm{fg}},T_{\mathrm{fg}})$ and $(I_{\mathrm{bg}},T_{\mathrm{bg}})$. We demonstrate in the supplementary material that FBD-CLIP remains effective across different background removal models and MLLMs.

\subsection{Discriminative Alignment}

After collaborative decomposition, the three training views are aligned by shared CLIP encoders through a discriminative objective that treats foreground and background as correlated yet distinct. This objective combines view-wise contrastive losses to strengthen matched associations and cross-view suppression to regularize mismatched ones. Together, they ensure that each visual view is reliably grounded in its corresponding text while remaining distinguishable from related but non-matching one. 

\subsubsection{View-wise Contrastive Learning}

As shown in Fig.~\ref{fig:2}(b), the original, foreground, and
background pairs are processed by the same image encoder \(f_I\) and
text encoder \(f_T\). The differently colored branches denote
different input views, while the encoder parameters are fully shared
across all branches.

Let
\(
\mathcal{A}=\{\mathrm{org},\mathrm{fg},\mathrm{bg}\}
\)
denote the three training views. Following
Long-CLIP~\cite{zhang2024long}, we extend the text encoder's
positional embeddings from 77 to 248 tokens through linear
interpolation.

For each view \(a\in\mathcal{A}\), the normalized image and text
embeddings of the \(i\)-th sample are:
\begin{equation}
v_a^{(i)}
=
\frac{f_I(I_a^{(i)})}
{\left\|f_I(I_a^{(i)})\right\|_2},
\quad
t_a^{(i)}
=
\frac{f_T(T_a^{(i)})}
{\left\|f_T(T_a^{(i)})\right\|_2}.
\end{equation}

For a batch of size \(B\), the image-to-text contrastive loss for
view \(a\) is:
\begin{equation}
\ell_{I\rightarrow T}^{a}
=
-\frac{1}{B}
\sum_{i=1}^{B}
\log
\frac{
\exp\left(v_a^{(i)}\cdot t_a^{(i)}/\tau\right)
}{
\sum_{j=1}^{B}
\exp\left(v_a^{(i)}\cdot t_a^{(j)}/\tau\right)
},
\end{equation}
where \(\tau\) is a learnable temperature parameter. The symmetric
text-to-image loss is:
\begin{equation}
\ell_{T\rightarrow I}^{a}
=
-\frac{1}{B}
\sum_{i=1}^{B}
\log
\frac{
\exp\left(t_a^{(i)}\cdot v_a^{(i)}/\tau\right)
}{
\sum_{j=1}^{B}
\exp\left(t_a^{(i)}\cdot v_a^{(j)}/\tau\right)
}.
\end{equation}
The bidirectional contrastive loss for view \(a\) is:
\begin{equation}
\mathcal{L}_{a}
=
\frac{1}{2}
\left(
\ell_{I\rightarrow T}^{a}
+
\ell_{T\rightarrow I}^{a}
\right).
\end{equation}

This yields the three losses illustrated in Fig.~\ref{fig:2}(b):
\(\mathcal{L}_{\mathrm{org}}\) preserves holistic alignment between
the original image and full caption,
\(\mathcal{L}_{\mathrm{fg}}\) aligns foreground objects with their
descriptions, and \(\mathcal{L}_{\mathrm{bg}}\) aligns background
context with their descriptions. Negatives are sampled only within
the same view to avoid treating semantically related views from
the same sample as conventional cross-view negatives.

\subsubsection{Cross-view Suppression}

\begin{figure}[t]
\centering
\includegraphics[width=\linewidth]{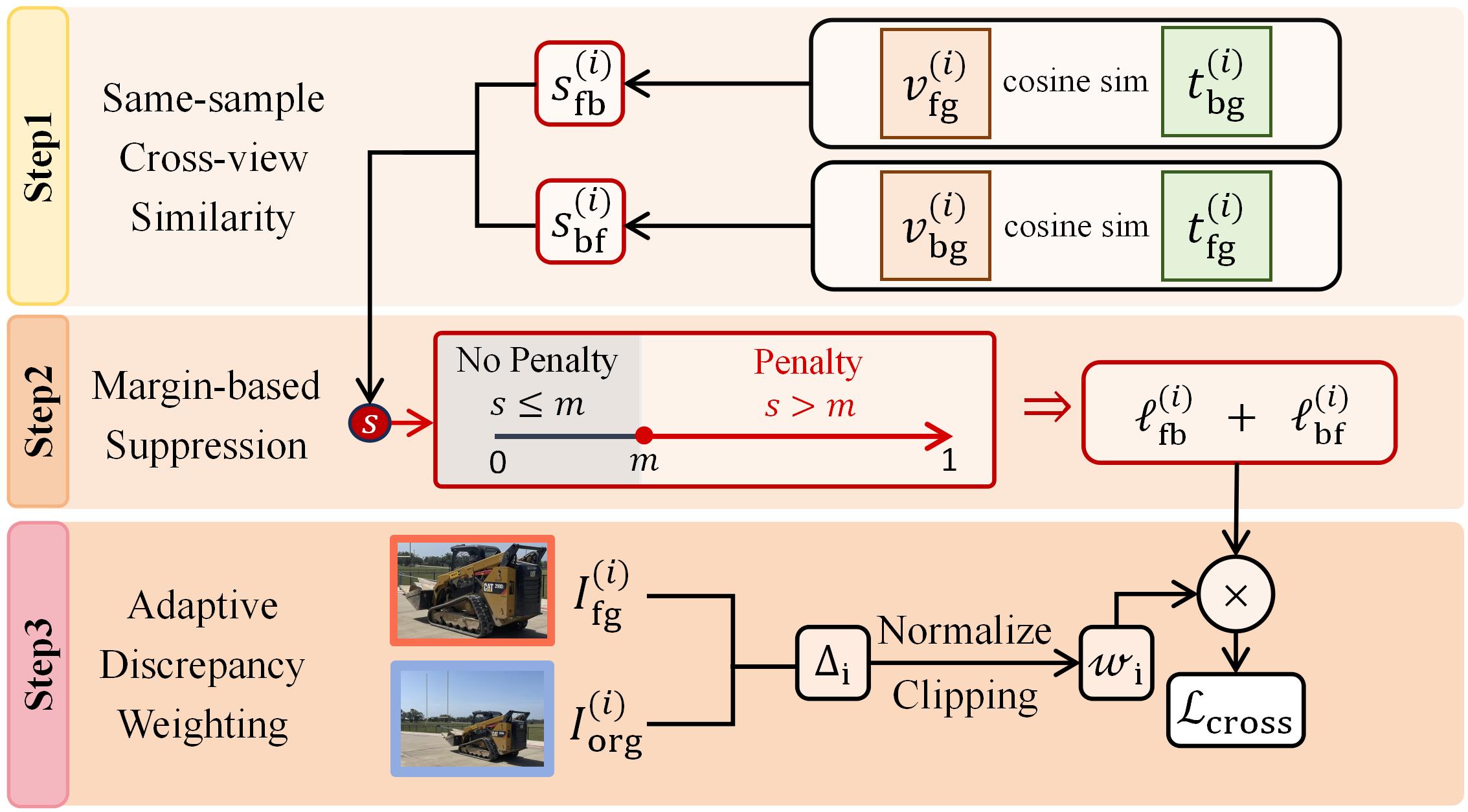}
\caption{
Detailed illustration of cross-view suppression.
Step 1 computes the two same-sample cross-view similarities.
Step 2 penalizes only the similarity exceeding the tolerance
threshold \(m\).
Step 3 derives a bounded adaptive weight \(w_i\) from the
pixel-level discrepancy between the foreground and original images
and applies it to the cross-view penalty.
}
\label{fig:3}
\end{figure}

View-wise contrastive learning aligns each view with its corresponding text, but does not explicitly prevent foreground and background from becoming overly similar within the same sample. We therefore introduce cross-view suppression, illustrated in Fig.~\ref{fig:3}, which regularizes same-sample cross-view similarities to keep foreground and background correlated yet distinguishable.

As shown in Step 1 of Fig.~\ref{fig:3}, we compute: $s_{\mathrm{fb}}^{(i)} = v_{\mathrm{fg}}^{(i)} \cdot t_{\mathrm{bg}}^{(i)}$ that measures the similarity between
foreground image and background text, and $s_{\mathrm{bf}}^{(i)} = v_{\mathrm{bg}}^{(i)} \cdot t_{\mathrm{fg}}^{(i)}$ that measures the similarity between background image and foreground text.

Foreground and background from the same scene are related but not interchangeable. Rather than treating them as conventional negatives, we use a margin $m$ to tolerate moderate cross-view similarity and penalize only the excess, as shown in Step 2 of Fig.~\ref{fig:3}:
\begin{equation}
\ell_{\mathrm{fb}}^{(i)}
=
\max
\left(
0,
s_{\mathrm{fb}}^{(i)}-m
\right),
\quad
\ell_{\mathrm{bf}}^{(i)}
=
\max
\left(
0,
s_{\mathrm{bf}}^{(i)}-m
\right).
\end{equation}
No penalty is applied when \(s\le m\), preserving natural
contextual correlation. Only the portion exceeding \(m\) is
penalized. The suppression is applied only to same-sample cross-view pairs; cross-sample relations remain governed by the contrastive objectives.

\begin{table*}[!thbp]
\centering
\small
\begin{tabular}{cc cccccc|cccccc}
\toprule
\multirow{2}{*}{Method} & \multirow{2}{*}{Venue}
&\multicolumn{6}{c|}{DOCCI}
&\multicolumn{6}{c}{DCI} \\
\cmidrule(lr){3-8}\cmidrule(lr){9-14}
& & T@1 & T@3 & T@5
& I@1 & I@3 & I@5 & T@1 & T@3 & T@5
& I@1 & I@3 & I@5
 \\
\midrule
Long-CLIP & ECCV24 & 58.04 & 78.31 & 84.80 & 58.80 & 78.29 & 84.80 & 51.48 & 68.48 & 75.14 & 51.78 & 68.98 & 76.14 \\
TULIP & ICLR25 & 72.55 & 89.18 & 93.59 & 71.96 & 89.75 & 93.53 & 36.87 & 52.33 & 58.68 & 38.22 & 52.38 & 58.23 \\
FineLIP   & CVPR25 & 74.61 & 90.06 & 94.08 & 73.84 & 90.53 & 94.55 & 66.68 & 80.89 & 85.49 & 67.48 & 81.74 & 86.54 \\
SmartCLIP & CVPR25 & 74.63 & 90.14 & 94.61 & 73.10 & 89.57 & 93.63 & 69.73 & 82.74 & 86.04 & 69.38 & 83.64 & 87.09 \\
GOAL      & CVPR25 & 78.65 & 93.57 & 96.61 & 80.02 & 93.57 & 96.59 & 72.59 & 85.39 & 89.19 & 72.94 & 85.54 & 88.79 \\
HiMo-CLIP      & AAAI26 & 80.84 & 94.12 & 96.71 & 80.33 & 93.51 & 96.57 & 70.64 & 83.54 & 87.64 & 71.24 & 84.29 & 87.94 \\
StructXLIP & CVPR26 & \underline{81.55} & 94.04 & 97.02 & 80.27 & 93.55 & \underline{96.65} & 74.64 & 86.14 & \underline{89.94} & \underline{73.89} & 85.79 & 89.09 \\
DeBias-CLIP & CVPR26 & 81.12 & \underline{94.57} & \underline{97.22} & \underline{80.57} & \underline{93.69} & 96.47 & \underline{75.09} & \underline{86.74} & \underline{89.94} & 73.54 & \underline{86.64} & \textbf{91.10} \\
\textbf{Ours} & $-$& \textbf{84.29} & \textbf{95.67} & \textbf{97.88} & \textbf{83.00} & \textbf{95.31} & \textbf{97.59} & \textbf{75.89} & \textbf{87.89} & \textbf{90.25} & \textbf{75.84} & \textbf{87.09} & \underline{89.94} \\
\bottomrule
\end{tabular}
\caption{In-domain retrieval performance on DOCCI and DCI. Best results in bold and second best underlined.}
\label{tab:in_domain_retrieval}
\end{table*}

\begin{table*}[t]
\centering
\small
\begin{tabular}{cc cccccc|cccccc}
\toprule
\multirow{2}{*}{Method} & \multirow{2}{*}{Venue}
&\multicolumn{6}{c|}{Train on DOCCI $\rightarrow$ Test on DCI}
&\multicolumn{6}{c}{Train on DCI $\rightarrow$ Test on DOCCI} 
\\
\cmidrule(lr){3-8}\cmidrule(lr){9-14}
& & T@1 & T@3 & T@5
& I@1 & I@3 & I@5 & T@1 & T@3 & T@5
& I@1 & I@3 & I@5
 \\
\midrule
Long-CLIP & ECCV24 & 46.72 & 63.28 & 69.58 & 45.47 & 62.38 & 68.18 & 53.16 & 73.49 & 81.53 & 52.88 & 73.94 & 80.76 \\
TULIP & ICLR25 & 57.08 & 71.99 & 77.59 & 58.98 & 73.44 & 79.04 & 41.57 & 60.20 & 67.71 & 39.90 & 58.16 & 66.02 \\
FineLIP   & CVPR25 &59.83 & 75.34 & 80.14 & 63.48 & 76.54 & 82.19 &67.49&86.02 & 91.02&68.71 & 86.90 & 91.94 \\
SmartCLIP & CVPR25 &62.13 & 76.34 & 81.94&61.73 & 75.64	& 80.44&68.20	& 85.53 & 90.90 & 68.41	& 86.31	& 90.96 \\
GOAL      & CVPR25 &62.93 & 78.09 & 82.64 & 66.63 & 78.44 & 82.84 & 70.67 & 87.82 & 91.96 & \underline{71.98} & 88.27 & 92.59 \\
HiMo-CLIP      & AAAI26 & \underline{67.98} & 80.24 & 84.44 & 65.78 &	78.44 & 82.79 & 70.53 & 87.76 & 92.33 & 70.04 & 87.61 & 92.06 \\
StructXLIP & CVPR26 &65.78 & 79.64 & 83.99 & 65.68 & 79.94 & 84.24 & 72.67 & 89.39 & 93.53 & 71.73 & 88.57 & 93.22 \\
DeBias-CLIP & CVPR26 &67.88 & \underline{81.44} & \underline{85.49} & \underline{67.18} & \underline{80.79} & \underline{85.29} & \underline{75.00} & \underline{90.53} & \textbf{94.75} & \textbf{73.88} & \textbf{90.06} & \underline{93.73}\\
\textbf{Ours} & $-$ & \textbf{70.29} & \textbf{83.49} & \textbf{87.84} & \textbf{70.44} & \textbf{82.49} & \textbf{86.89} & \textbf{75.41} & \textbf{90.67} & \underline{94.25} & \textbf{73.88} & \underline{89.96} & \textbf{94.27} \\
\bottomrule
\end{tabular}
\caption{Cross-domain retrieval performance between DOCCI and DCI. Best results in bold and second best underlined.}
\label{tab:cross_domain_retrieval}
\end{table*}

However, not all samples need the same suppression strength. We therefore adapt the suppression strength according to the pixel-wise discrepancy between the foreground and the original image: when the discrepancy is large, the foreground appearance is markedly different from the overall scene, justifying a stronger cross-view suppression. As shown in Step 3 of Fig.~\ref{fig:3}, we use the pixel-wise difference between the original image and the foreground view as a proxy for this discrepancy. Note that the foreground view is resized to the same spatial resolution as the original image, yet its content has been scaled, so the two images do not share strict spatial correspondence. Nevertheless, their pixel-wise difference still measures the appearance contrast between the isolated foreground region and the full scene.

Specifically, the mean absolute pixel discrepancy for the \(i\)-th sample is:
\begin{equation}
\Delta_i
=
\frac{1}{|\Omega|}
\sum_{p\in\Omega}
\left|
I_{\mathrm{fg}}^{(i)}(p)
-
I_{\mathrm{org}}^{(i)}(p)
\right|,
\end{equation}
where \(\Omega\) includes all spatial positions and color channels.
We first compute the batch mean, then obtain the normalized and clipped sample weight:
\begin{equation}
\bar{\Delta}
=
\frac{1}{B}
\sum_{i=1}^{B}
\Delta_i,
\
w_i
=
\operatorname{clip}
\left(
\frac{\Delta_i}
{\bar{\Delta}+\epsilon},
w_{\min},
w_{\max}
\right),
\end{equation}

where \(\epsilon\) ensures numerical stability. The bounds \(w_{\min}\) and \(w_{\max}\) prevent a small number of extreme samples from dominating the regularization.

As illustrated in the lower-right part of Fig.~\ref{fig:3}, the final
cross-view suppression loss is:
\begin{equation}
\mathcal{L}_{\mathrm{cross}}
=
\frac{1}{2B}
\sum_{i=1}^{B}
w_i
\left(
\ell_{\mathrm{fb}}^{(i)}
+
\ell_{\mathrm{bf}}^{(i)}
\right).
\end{equation}

\subsubsection{Overall Objective and Inference}

The overall objective combines view-wise
alignment and cross-view suppression:
\begin{equation}
\mathcal{L}_{\mathrm{total}}
=
\mathcal{L}_{\mathrm{org}}
+
\lambda_{\mathrm{fg}}\mathcal{L}_{\mathrm{fg}}
+
\lambda_{\mathrm{bg}}\mathcal{L}_{\mathrm{bg}}
+
\lambda_{\mathrm{cross}}\mathcal{L}_{\mathrm{cross}},
\end{equation}
where \(\lambda_{\mathrm{fg}}\), \(\lambda_{\mathrm{bg}}\), and
\(\lambda_{\mathrm{cross}}\) control the corresponding loss terms.
Fig.~\ref{fig:2}(b) illustrates how the four objectives jointly
optimize the shared encoders.

The decomposition models and decomposed views are used only during
offline preprocessing and fine-tuning. At inference time, only the
original-image and full-caption branch in Fig.~\ref{fig:2}(b) are
retained. FBD-CLIP therefore introduces no additional inference overhead beyond the 248-token long-text CLIP backbone.

\section{Experiments}
\subsection{Experimental Setup}

\subsubsection{Datasets and evaluation}
We evaluate FBD-CLIP on two dense-caption benchmarks, DOCCI~\cite{onoe2024docci} and DCI~\cite{urbanek2024picture}, and on two short-caption benchmarks COCO~\cite{lin2014microsoft} and Flickr30k~\cite{young2014image} for transfer evaluation.

We report Recall@K (T@K for Text-to-Image and I@K for Image-to-Text retrieval) with \(\text{K}\in\{1,3,5\}\) for DOCCI and DCI and \(\text{K}\in\{1,5,10\}\) for COCO and Flickr30k. A query is counted as successful when its ground-truth match ranks within the top-K retrieved samples.

\subsubsection{Implementation details}
All main comparisons use a CLIP ViT-B/16
backbone~\cite{radford2021learning,dosovitskiy2021imageworth16x16words}. Following
Long-CLIP~\cite{zhang2024long}, the text positional embeddings are
interpolated from 77 to 248 tokens. Images are resized to
\(224\times224\), and the model is fine-tuned for 10 epochs with a
batch size of 16. We set the cross-view tolerance threshold to
\(m=0.2\), the adaptive weight bounds to
\((w_{\min},w_{\max})=(0.8,1.2)\), and
\(\lambda_{\mathrm{fg}}=\lambda_{\mathrm{bg}}
=\lambda_{\mathrm{cross}}=0.25\). The per-batch training time of our method is approximately \(0.47\)s, while the baseline models range from \(0.15\)s to \(1.20\)s, as reported in Tab.~\ref{tab:discriminability_ratios}. For DOCCI and DCI, we observe that approximately 1–2\% of samples fail the decomposition process; these samples are excluded from the decomposed views and fall back to standard contrastive learning, \textit{i.e.,} with only $\mathcal{L}_{\mathrm{org}}$ applied. More details are provided in the supplementary material.

We compare with Long-CLIP~\cite{zhang2024long},
TULIP~\cite{najdenkoska2025tuliptokenlengthupgradedclip},
FineLIP~\cite{asokan2025finelip},
SmartCLIP~\cite{xie2025smartclip},
GOAL~\cite{choi2025goal},
HiMo-CLIP~\cite{wu2026himo},
StructXLIP~\cite{ruan2026structxlip}, and
DeBias-CLIP~\cite{lavoie2026clip}. For fair comparison, we re-implement all baselines under the same training and evaluation settings.

\begin{table}[t]
\centering
\small
\setlength{\tabcolsep}{3pt}
\begin{tabular}{c ccc|ccc}
\toprule
\multirow{2}{*}{Method}
&\multicolumn{3}{c|}{DOCCI}
&\multicolumn{3}{c}{DCI} \\
\cmidrule(lr){2-4}\cmidrule(lr){5-7}
& $R_\text{fg}$ & $R_\text{bg}$ & Train Time & $R_\text{fg}$ & $R_\text{bg}$ & Train Time
 \\
\midrule
Long-CLIP & 1.20 & 0.92 & 0.21s & 1.05 & 0.99 & 0.22s\\
TULIP & 1.31 & 0.86 & 0.39s & 1.19 & 0.91 & 0.35s \\
FineLIP & 1.36 & 0.88 & 0.37s & 1.26 & 0.93 & 0.42s \\
SmartCLIP & 1.32 & 0.88 & 0.15s & 1.23 & 0.94 & 0.15s \\
GOAL & 1.17 & 0.94 & 1.20s & 1.16 & 0.95 & 1.15s \\
HiMo-CLIP & 1.06 & 0.98 & 0.41s & 1.06 & 0.98 & 0.29s \\
StructXLIP & 1.42 & 0.91 & 0.57s & 1.37 & 0.90 & 0.54s \\
DeBias-CLIP & 1.18 & 0.99 & 0.33s & 1.20 & 0.97 & 0.33s \\
\textbf{Ours} & \textbf{2.02} & \textbf{1.73} & 0.47s &  \textbf{2.14} & \textbf{1.26} & 0.48s \\
\bottomrule
\end{tabular}
\caption{Foreground/background discriminability ratios and per-batch training time on DOCCI and DCI.}
\label{tab:discriminability_ratios}
\end{table}

\begin{table}[t]
\setlength{\tabcolsep}{4pt}
\centering
\small
\begin{tabular}{l ccc|ccc}
\toprule
Method & T@1 & T@3 & T@5
& I@1 & I@3 & I@5 \\
\midrule
Long-CLIP     & 58.04 & 78.31 & 84.80 & 58.80 & 78.29 & 84.80 \\
Long-CLIP++   & \textbf{61.94} & \textbf{81.29} & \textbf{87.73} & \textbf{60.75} & \textbf{80.90} & \textbf{87.37} \\
\cmidrule(lr){1-7}
FineLIP       & 74.61 & 90.06 & 94.08 & 73.84 & 90.53 & 94.55 \\
FineLIP++     & \textbf{75.75} & \textbf{90.14} & \textbf{94.37} & \textbf{76.71} & \textbf{91.63} & \textbf{95.18} \\
\cmidrule(lr){1-7}
SmartCLIP     & 74.63 & 90.14 & 94.61 & 73.10 & 89.57 & 93.63 \\
SmartCLIP++   & \textbf{75.78} & \textbf{91.57} & \textbf{95.39} & \textbf{75.98} & \textbf{91.47} & \textbf{94.71} \\
\cmidrule(lr){1-7}
GOAL          & 78.65 & 93.57 & 96.61 & 80.02 & 93.57 & 96.59 \\
GOAL++        & \textbf{81.27} & \textbf{94.37} & \textbf{96.88} & \textbf{80.39} & \textbf{94.04} & \textbf{96.75} \\
\cmidrule(lr){1-7}
StructXLIP          & 81.55 & 94.04 & 97.02 & 80.27 & 93.55 & 96.65 \\
StructXLIP++        & \textbf{83.24} & \textbf{95.10} & \textbf{97.47} & \textbf{81.73} & \textbf{94.84} & \textbf{97.49} \\
\cmidrule(lr){1-7}
DeBias-CLIP & 81.12 & 94.57 & 97.22 & 80.57 & 93.69 & 96.47 \\
DeBias-CLIP++ & \textbf{83.33} & \textbf{94.80} & \textbf{97.35} & \textbf{81.86} & \textbf{94.71} & \textbf{97.16} \\
\bottomrule
\end{tabular}
\caption{Plug-and-play performance of FBD-CLIP on DOCCI. ``Method++'' denotes incorporating our auxiliary losses into baselines. Best results in each group are bold.}
\label{tab:docci_plug_and_play}
\end{table}

\begin{table}[t]
\setlength{\tabcolsep}{1.8pt}
\centering
\small
\begin{tabular}{l l ccc|ccc}
\toprule
Dataset & Method
& T@1 & T@5 & T@10
& I@1 & I@5 & I@10 \\
\midrule
\multirow{5}{*}{COCO}
& CLIP & 32.34 & 56.90 & 67.94 & 35.92 & 61.08 & 71.62 \\
& HiMo-CLIP & 33.94 & 59.24 & 70.06 & 35.76 & 60.94 & 71.76 \\
& StructXLIP & \underline{36.96} & \underline{63.50} & \underline{73.08} & \underline{38.34} & \underline{64.08} & \underline{74.64} \\
& DeBias-CLIP & 36.38 & 63.26 & 72.98 & 37.94 & 63.36 & 73.78 \\
& \textbf{Ours} & \textbf{38.32} & \textbf{63.70} & \textbf{74.00} & \textbf{38.60} & \textbf{64.58} & \textbf{75.14} \\
\cmidrule(lr){1-8}
\multirow{5}{*}{Flickr30k}
& CLIP & 12.35 & 63.61 & 75.27 & 16.45 & 62.45 & 76.92 \\
& HiMo-CLIP & 14.58 & 65.17 & 77.34 & 16.49 & 64.28 & 78.66 \\
& StructXLIP & 15.48 & \underline{68.99} & \underline{79.74} & 16.59 & \underline{66.35} & \underline{80.34} \\
& DeBias-CLIP & \underline{15.62} & 67.75 & 79.13 & \underline{16.73} & 65.33 & 79.15 \\
& \textbf{Ours} & \textbf{15.90} & \textbf{70.36} & \textbf{81.66} & \textbf{17.12} & \textbf{67.06} & \textbf{81.36} \\
\bottomrule
\end{tabular}
\caption{Short-text retrieval performance. Methods are fine-tuned on DCI, evaluated on COCO and Flickr30k. Best results are bold and second best underlined.}
\label{tab:dci_short_text_retrieval}
\end{table}

\subsection{Main Retrieval Results}

\paragraph{In-domain dense-caption retrieval}
Tab.~\ref{tab:in_domain_retrieval} reports retrieval performance when each model is trained and tested on the same dataset. FBD-CLIP achieves the best result on 11 of the 12 reported metrics.

On DOCCI, FBD-CLIP obtains \(84.29\%\) T@1 and \(83.00\%\) I@1, improving over the strongest compared baselines by \(2.74\%\) and \(2.43\%\), respectively. On DCI, it achieves \(75.89\%\) T@1 and \(75.84\%\) I@1 in the two retrieval directions, exceeding the strongest baselines by \(0.80\%\) and \(1.95\%\). At higher recall levels, our method also matches or exceeds the best baseline on all reported metrics. Overall, the results support the effectiveness of discriminative alignment for in-domain dense-caption retrieval.

\paragraph{Bidirectional cross-dataset retrieval}
We next train on one dense-caption dataset and directly evaluate on the other. As shown in Tab.~\ref{tab:cross_domain_retrieval}, FBD-CLIP obtains the best or tied-best result on 10 of the 12 reported metrics.

When trained on DOCCI and tested on DCI, FBD-CLIP ranks first on all six metrics. Its T@1 and I@1 are \(70.29\%\) and \(70.44\%\), exceeding the strongest compared baselines by \(2.31\%\) and \(3.2\%\), respectively. In the reverse DCI-to-DOCCI direction, FBD-CLIP achieves the best T@1, T@3, and I@5, ties the best I@1, and closely matches the best baseline on T@5 and I@3. These results support effective bidirectional transfer between the two evaluated dense-caption datasets.

\subsection{Foreground/Background Discriminability}

To assess whether each visual view preferentially matches its corresponding text, we define two discriminability ratios:
\begin{equation}
R_{\mathrm{fg}}
=
\frac{
\operatorname{sim}(I_{\mathrm{fg}},T_{\mathrm{fg}})
}{
\operatorname{sim}(I_{\mathrm{fg}},T_{\mathrm{bg}}) + \epsilon
},
\;
R_{\mathrm{bg}}
=
\frac{
\operatorname{sim}(I_{\mathrm{bg}},T_{\mathrm{bg}})
}{
\operatorname{sim}(I_{\mathrm{bg}},T_{\mathrm{fg}}) + \epsilon
}.
\end{equation}
Values above one indicate that the matched text is preferred over the opposite one, $\epsilon$ avoids division by zero. Each similarity term is averaged over all test set samples. These ratios serve as diagnostic evidence for whether the model maintains discriminability between foreground and background—a core objective of our discriminative alignment—rather than a measure of statistical independence between the two views.

As shown in Tab.~\ref{tab:discriminability_ratios}, the compared methods exhibit limited discriminability between foreground and background. In particular, their background ratios remain close to or below one, indicating that the matched background text does not receive a higher preference than the foreground text.

On DOCCI, FBD-CLIP obtains \(R_{\mathrm{fg}}=2.02\) and \(R_{\mathrm{bg}}=1.73\), corresponding to relative improvements of approximately \(42\%\) and \(75\%\) over the strongest compared baseline for each ratio. On DCI, it achieves \(R_{\mathrm{fg}}=2.14\) and \(R_{\mathrm{bg}}=1.26\). These results validate the effectiveness of our collaborative decomposition and discriminative alignment in maintaining foreground-background distinguishability.

\begin{table}[t]
\setlength{\tabcolsep}{2.2pt}
\centering
\small
\begin{tabular}{ccccc|ccc|ccc}
\toprule
\multicolumn{5}{c|}{Loss Terms}
& \multicolumn{6}{c}{DOCCI} \\
\cmidrule(lr){1-5} \cmidrule(lr){6-11}
$\mathcal{L}_\text{fg}$ & $\mathcal{L}_\text{bg}$ & $\mathcal{L}_\text{cross}$ &
$w$ & $\text{clip}$ & T@1 & T@3 & T@5
& I@1 & I@3 & I@5 \\
\midrule
$\times$ & $\times$ & $\times$ & $\times$ & $\times$
& 80.51 & 93.86 & 96.47 & 79.41 & 93.55 & 96.39\\
$\checkmark$ & $\times$ & $\times$ & $\times$ & $\times$
& 81.74 & 94.31 & 96.95 & 80.83 & 94.03 & 96.84 \\
$\checkmark$ & $\checkmark$ & $\times$ & $\times$ & $\times$
& 84.16 & 95.55 & 97.82 & 82.08 & 94.96 & 97.51 \\
$\checkmark$ & $\checkmark$ & $\checkmark$ & $\times$ & $\times$
& 84.02 & \textbf{95.76} & 97.71 & 82.63 & 95.22 & 97.51 \\
$\checkmark$ & $\checkmark$ & $\checkmark$ & $\checkmark$ & $\times$
& 83.86 & 95.63 & 97.78 & 82.45 & \textbf{95.33} & \textbf{97.76} \\
$\checkmark$ & $\checkmark$ & $\checkmark$ & $\checkmark$ & $\checkmark$ &
\textbf{84.29} & 95.67 & \textbf{97.88} & \textbf{83.00} & 95.31 & 97.59 \\
\bottomrule
\end{tabular}
\caption{Ablation on losses for DOCCI. Each row adds one additional loss term to the previous configuration.}
\label{tab:ablation_loss}
\end{table}

\begin{figure}[t]
\centering
\includegraphics[width=\linewidth]{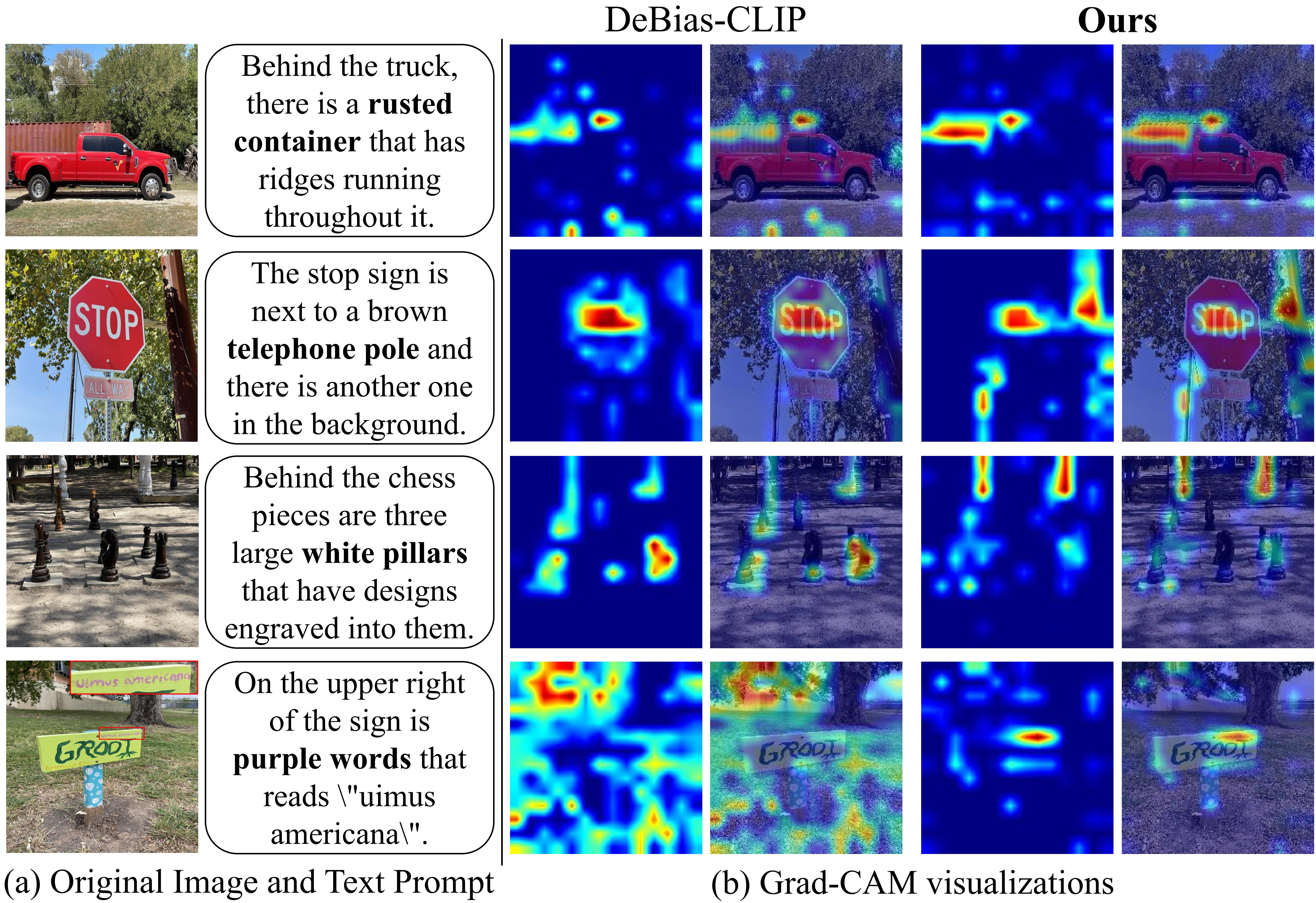}
\caption{
Qualitative Grad-CAM~\cite{selvaraju2017grad} comparison between DeBias-CLIP and FBD-CLIP on four separate image-query pairs. Best viewed in color and zoomed in.
}
\label{fig:gradcam}
\end{figure}

\subsection{Compatibility with Existing Objectives}

We examine whether our discriminative alignment objective can be integrated as a plug-and-play enhancement into existing CLIP fine-tuning methods. Specifically, we retain the original objectives of Long-CLIP, FineLIP, SmartCLIP, GOAL, StructXLIP, and DeBias-CLIP, and add our auxiliary losses. The resulting variants are denoted as ``Method++''.

As shown in Tab.~\ref{tab:docci_plug_and_play}, incorporating our auxiliary losses consistently improves all 36 reported DOCCI retrieval entries across the six evaluated methods. The magnitude of improvement varies, but no metric degrades. These results confirm the general applicability of FBD-CLIP as a plug-and-play enhancement for a wide range of CLIP fine-tuning frameworks.

\subsection{Short-Caption Transfer}
We fine-tune on DCI and test on COCO and Flickr30k to evaluate short-text capability after adapting to dense captions. We include the original CLIP ViT-B/16 backbone as an additional reference, and compare against four best-performing baselines on long-text retrieval.

As shown in Tab.~\ref{tab:dci_short_text_retrieval}, all methods fine-tuned on DCI outperform the original CLIP backbone on short-text benchmarks, indicating that adapting to dense captions does not come at the cost of forgetting short-text knowledge. FBD-CLIP ranks first on all 12 reported metrics. On COCO, it obtains \(38.32\%\) T@1 and \(38.60\%\) I@1. On Flickr30k, the corresponding scores are \(15.90\%\) and \(17.12\%\). These results demonstrate that FBD-CLIP generalizes well across caption lengths.

\subsection{Further Analysis}

\paragraph{Ablation studies}

Tab.~\ref{tab:ablation_loss} ablates each training component. The global-alignment-only baseline achieves \(80.51\%\) T@1 and \(79.41\%\) I@1. Adding \(\mathcal{L}_{\mathrm{fg}}\) improves them to \(81.74\%\) and \(80.83\%\), and further adding \(\mathcal{L}_{\mathrm{bg}}\) raises them to \(84.16\%\) and \(82.08\%\), indicating that view-wise contrastive losses contribute the majority of the retrieval gain.

Adding unweighted \(\mathcal{L}_{\mathrm{cross}}\) yields mixed effects: T@1 slightly drops to \(84.02\%\), while I@1 rises to \(82.63\%\). Adaptive weighting without clipping gives \(83.86\%\) and \(82.45\%\). With clipping to \([0.8,1.2]\), the full model achieves the best results: \(84.29\%\) T@1 and \(83.00\%\) I@1. These results confirm that view-wise contrastive losses provide the primary alignment signal, while bounded adaptive weighting stabilizes cross-view suppression for optimal discriminative alignment.

\begin{figure}[t]
\centering
\includegraphics[width=\linewidth]{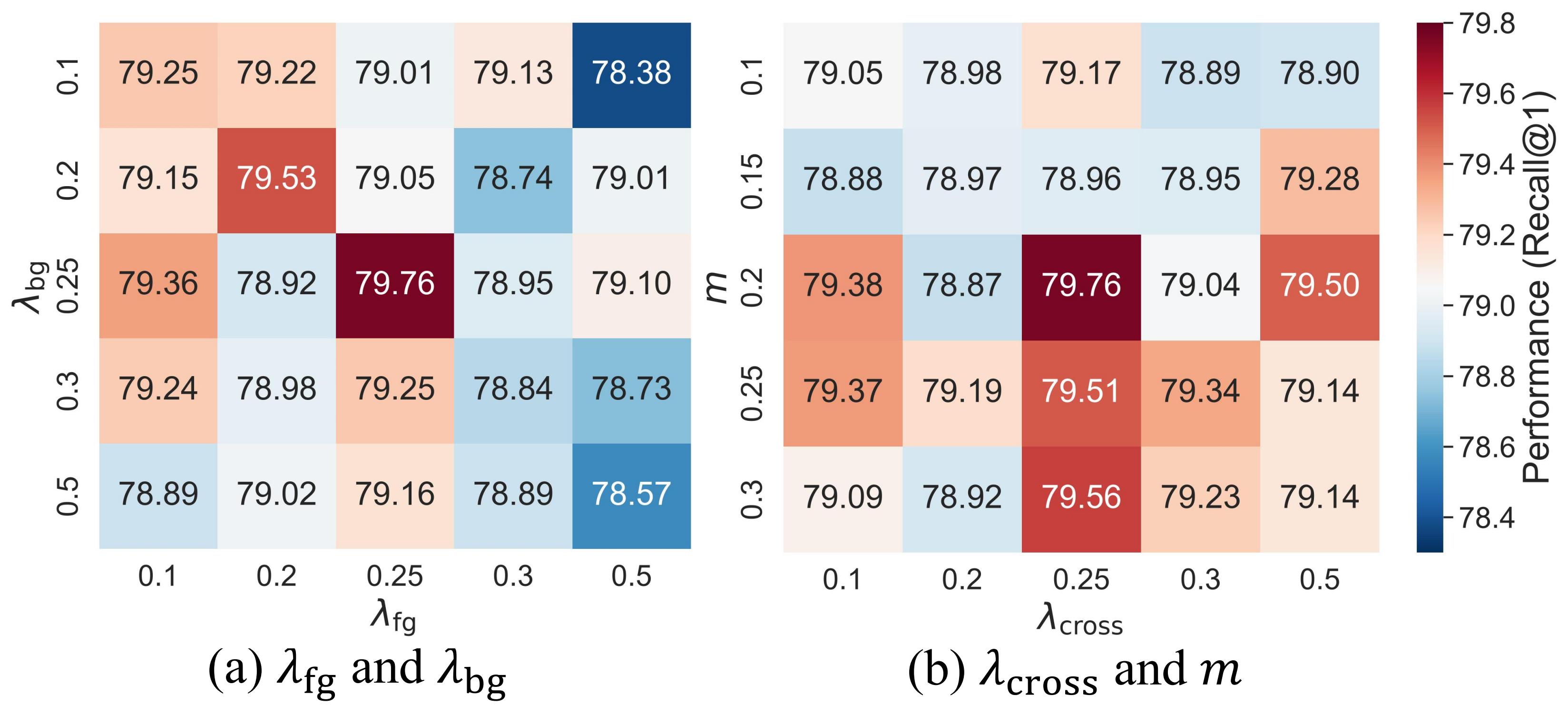}
\caption{
Parameter sensitivity measured by Recall@1 averaged across both retrieval directions on DOCCI and DCI.
Joint variation of (a) \(\lambda_{\mathrm{fg}}\) and
\(\lambda_{\mathrm{bg}}\), with
\(\lambda_{\mathrm{cross}}=0.25\) and \(m=0.2\)
(b) \(\lambda_{\mathrm{cross}}\) and \(m\), with
\(\lambda_{\mathrm{fg}}=\lambda_{\mathrm{bg}}=0.25\).
}
\label{fig:sensitivity}
\end{figure}

\paragraph{Grad-CAM visualization}
Fig.~\ref{fig:gradcam} presents four image-query examples. The best-performing baseline DeBias-CLIP produces scattered attention that activates only partially on the described regions, while FBD-CLIP generates more focused and spatially accurate attention, correctly localizing the multiple semantic elements specified by the queries. These qualitative results demonstrate FBD-CLIP's improved fine-grained scene understanding, consistent with the discriminative alignment objective of our framework.

\paragraph{Parameter sensitivity}
Fig.~\ref{fig:sensitivity} reports Recall@1 averaged over DOCCI and DCI across both retrieval directions. In Fig.~\ref{fig:sensitivity}(a), performance peaks at \(\lambda_{\mathrm{fg}}=\lambda_{\mathrm{bg}}=0.25\) within a range of \(78.38\%\) to \(79.76\%\). In Fig.~\ref{fig:sensitivity}(b), the optimal setting is \(\lambda_{\mathrm{cross}}=0.25\) and \(m=0.2\), with performance ranging from \(78.87\%\) to \(79.76\%\). Our adopted configuration achieves the highest average performance across both panels.

\section{Conclusion}
We present FBD-CLIP, a framework that collaboratively decomposes images and captions into foreground and background views and aligns them through a discriminative objective with view-wise contrastive losses and cross-view suppression. Unlike prior methods that treat foreground and background as one, our approach explicitly separates and aligns them as correlated yet distinct, enabling structured representations. Extensive results show that FBD-CLIP improves cross-modal retrieval and serves as a plug-and-play enhancement for existing fine-tuning frameworks. For future work, we plan to extend the decomposition to finer-grained semantic structures like object-level attributes, and to apply the alignment to other modalities including video and audio.

\section{Acknowledgements}
This work was supported by the Basic and Applied Basic
Research Foundation of Guangdong Province (2024A1515012287), National Key R\&D Program of China (2023YFA1011601).

\bibliography{aaai2027}

\appendix
\eject

\section*{Supplementary Material}

\begin{center}
    \textbf{\Large Contents}
\end{center}

\noindent\textbf{A\quad Experimental Details}\\
\hspace*{2em}A.1\quad Datasets\\
\hspace*{2em}A.2\quad Training Details\\
\hspace*{2em}A.3\quad Foreground-Background Decomposition\\

\noindent\textbf{B\quad Extended Discussion}\\
\hspace*{2em}B.1\quad Figure-Ground Segregation\\
\hspace*{2em}B.2\quad Decomposition Analysis on DOCCI and DCI\\

\noindent\textbf{C\quad Additional Experiment Results}\\
\hspace*{2em}C.1\quad Training with Larger Backbone\\
\hspace*{2em}C.2\quad More Short-Text Retrieval Results\\
\hspace*{2em}C.3\quad Full-Rank Plug-and-Play Performance\\
\hspace*{2em}C.4\quad Random Views \& Blur Sensitivity\\
\hspace*{2em}C.5\quad Sensitivity Analysis on \((w_{\min}, w_{\max})\)\\
\hspace*{2em}C.6\quad Ablation on Decomposers\\
\hspace*{2em}C.7\quad Training Dynamics of Cross-View Suppression\\
\hspace*{2em}C.8\quad More Grad-CAM Visualizations\\
\hspace*{2em}C.9\quad Element- and Scene-level Breakdown\\
\hspace*{2em}C.10\quad Additional Ablation on Cross-View Suppression\\
\hspace*{2em}C.11\quad Qualitative Decomposition Results\\
\hspace*{2em}C.12\quad Failure Cases\\

\setcounter{secnumdepth}{2}

\section{Experimental Details}
\subsection{Datasets}
We fine-tune FBD-CLIP on two widely used long-text retrieval benchmarks, DOCCI~\cite{onoe2024docci} and DCI~\cite{urbanek2024picture}. Following the split protocols of~\cite{choi2025goal}, DOCCI contains 9,647 training and 5,100 test samples, while DCI contains 5,806 training and 1,999 test samples. For each dataset, we generate training triplets (original, foreground, and background views) using our foreground-background decomposition module. To further assess the generalization of the fine-tuned models, we evaluate short-text retrieval performance on the COCO2017~\cite{lin2014microsoft} validation set (5,000 samples) and the Flickr30k~\cite{young2014image} validation set (5,070 samples). For COCO, since each image is associated with five human-annotated captions, we randomly sample one caption per image during evaluation to form a single reference per query. All training and testing data used in this work will be made publicly.

\subsection{Training Details}
For the ViT-B/16 backbone, experiments are conducted on a server running Ubuntu 24.04 LTS. The system is equipped with an Intel Xeon Gold 6330 CPU and 251GB of RAM, training is performed on a single NVIDIA RTX 3090 GPU (24 GB VRAM). For the ViT-L/14 backbone, experiments are conducted on a server running CentOS 8.4.2105. The system is equipped with an Intel Xeon Platinum 8358P CPU and 503GB of RAM, training is performed on a single NVIDIA A800 GPU (80 GB VRAM).  
The software environment consisted of CUDA 12.6, Torch 2.8.0, Transformers 4.47.0, and Python 3.10 for both variants. All other dependencies followed the standard configurations provided by the respective libraries.

We set the initial learning rate to \(5\times10^{-6}\) and adopt a cosine annealing scheduler that reduces it to zero during fine‑tuning, with a weight decay of 0.05. We use random seed 42 for training and random seed 1337 for evaluation. 

We compare our method against a comprehensive set of state-of-the-art CLIP fine-tuning approaches for long-text alignment:

\textbf{Long-CLIP}~\cite{zhang2024long} is the first work to systematically address CLIP's 77-token limitation. It extends the text input length to 248 tokens via knowledge-preserved positional embedding interpolation, while using principal component analysis (PCA) to extract coarse-grained image components aligned with short text summaries, thereby preserving short-text performance while unlocking long-text capability. This work lays the foundation for all subsequent long-text CLIP methods.

\textbf{TULIP}~\cite{najdenkoska2025tuliptokenlengthupgradedclip} adopts a different technical approach by replacing CLIP's absolute positional embeddings with rotary relative positional encodings (RoPE), which naturally supports arbitrary-length text inputs. It further employs knowledge distillation from the original CLIP model to retain short-text capability.

\textbf{FineLIP}~\cite{asokan2025finelip} focuses on fine-grained alignment. It introduces an Adaptive Token Refinement Module (ATRM) that dynamically aggregates local image and text tokens to increase information density, and then applies token-to-token cross-modal interaction with a triplet loss to achieve precise fine-grained alignment.

\textbf{SmartCLIP}~\cite{xie2025smartclip} takes a theoretical perspective by formulating vision-language alignment as a latent variable identification problem. It introduces a mask network that dynamically selects the most relevant concept dimensions from image representations based on the text content, enabling modular alignment with provable block-wise identifiability guarantees.

\begin{figure}[t]
    \centering
    \includegraphics[width=\linewidth]{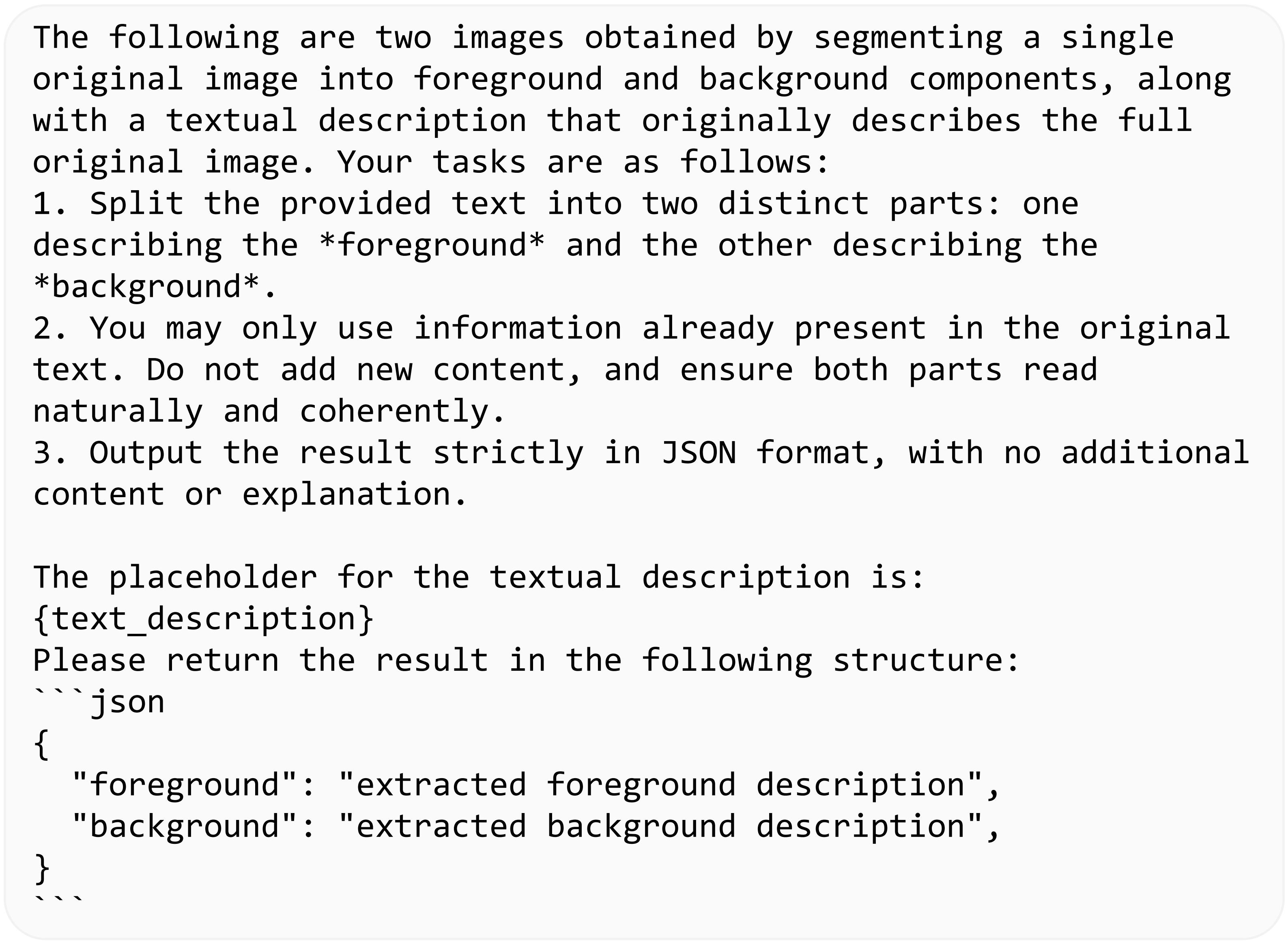}
    \caption{Prompt for foreground-background textual decomposition with explicit constraints against content hallucination.}
    \label{fig:prompt}
\end{figure}

\begin{algorithm}[t]
\caption{Foreground-Background Image Decomposition using RMBG-2.0}
\label{alg:segmentation}
\begin{algorithmic}[1]
\REQUIRE Input image directory $\mathcal{D}_{\text{img}}$, output directory $\mathcal{D}_{\text{out}}$, RMBG-2.0 model $\mathcal{M}$, threshold $\tau=0.5$
\ENSURE Foreground image $I_\mathrm{fg}$ and background image $I_\mathrm{bg}$ for each input image

\FOR{each image file $f \in \mathcal{D}_{\text{img}}$}
    \STATE Load image $I \gets \text{Image.open}(f)$
    \STATE Preprocess $I$ to tensor: $x \gets \mathcal{T}_{\text{resize}}(I)$ normalized to [0,1]
    \STATE Forward through model: $\tilde{M} \gets \sigma(\mathcal{M}(x))$ \COMMENT{sigmoid output, range [0,1]}
    \STATE Resize prediction to original size: $\tilde{M} \gets \text{resize}(\tilde{M}, \text{size}=I.\text{size})$
    \STATE Binarize with threshold $\tau$: $M(p) \gets \mathbf{1}[\tilde{M}(p) > \tau]$ \COMMENT{$M(p) \in \{0,1\}$}
    \STATE Save ${M}$ to $\mathcal{D}_{\text{out}}$
\ENDFOR
\RETURN Binary foreground mask $M(p) \in \{0,1\}$
\end{algorithmic}
\end{algorithm}

\textbf{GOAL}~\cite{choi2025goal} addresses global-local alignment by employing SAM to segment images into semantic regions and splitting long captions into individual sentences. It matches each sentence to its most relevant image region via CLIP embeddings, and propagates local correspondences to global representations through token similarity learning.

\textbf{HiMo-CLIP}~\cite{wu2026himo} focuses on the hierarchical semantic structure of long texts. It extracts multi-granularity semantic components from text via in-batch PCA, and designs a monotonicity-aware contrastive loss that enforces stronger alignment for more complete text descriptions.

\textbf{StructXLIP}~\cite{ruan2026structxlip} takes a structural perspective by extracting edge maps from images and filtering appearance-related words (colors, materials) from captions to construct structure-centric multimodal views. It leverages global and local structural alignment losses to enhance the model's understanding of geometric and spatial relationships.

\textbf{DeBias-CLIP}~\cite{lavoie2026clip} identifies that long-text datasets typically begin with a summary sentence, which induces early-token bias in models. It mitigates this through caption-level augmentations—removing the summary sentence, randomly sampling from remaining sentences, and adding prefix padding—to force the model to attend to the full text rather than relying solely on the opening summary.

\subsection{Foreground-Background Decomposition}
We decompose each image-caption pair into foreground and background views using RMBG‑2.0~\cite{BiRefNet} for visual separation and Qwen3.5‑122B‑A10B~\cite{qwen3.5} for textual decomposition.

For visual decomposition, we first apply RMBG-2.0~\cite{BiRefNet} to segment the foreground from the input image, with the detailed procedure described in Algorithm~\ref{alg:segmentation}. Given an input image \(I_{\mathrm{org}}\), the model produces a binary foreground mask \(M \in \{0,1\}^{H \times W}\), where \(M(p)=1\) indicates pixel \(p\) belongs to the foreground. The foreground training view \(I_{\mathrm{fg}}\) is obtained by cropping the minimum bounding box of \(M\) and resizing to the same spatial dimensions as \(I_{\mathrm{org}}\), preserving the fine-grained appearance of the foreground while removing most of the surrounding context. For the background training view \(I_{\mathrm{bg}}\), we retain the original background and replace the foreground region with its Gaussian-blurred content using a blur kernel of \((31, 31)\) and \(\sigma = 20\). This blurring strategy suppresses fine-grained object identity while preserving coarse spatial occupancy and natural visual structure.

For textual decomposition, we construct two auxiliary images and feed them together with the original caption into Qwen3.5‑122B‑A10B to produce corresponding foreground and background texts. The prompt used for textual decomposition is illustrated in Fig.~\ref{fig:prompt}. It contains three key instructions. First, the MLLM is explicitly required to split the original caption into two parts: one describing the foreground and the other describing the background. Second, and most importantly, the model is strictly constrained to use only information already present in the original text—it is prohibited from introducing new objects, attributes, relations, or scene descriptions. Third, the output is mandated to follow a clean JSON format for unambiguous parsing. This design ensures that the decomposed foreground and background texts remain faithful to the original caption, minimizing hallucinated supervision and preserving semantic consistency throughout fine-tuning.

All decomposition operations are performed offline before fine-tuning. RMBG-2.0 is deployed on a single NVIDIA RTX 3090 GPU, while Qwen3.5-122B-A10B runs on two NVIDIA H200 GPUs. Processing the DOCCI and DCI datasets through the complete collaborative decomposition pipeline takes approximately 4 hours per dataset. Importantly, since the decomposition is executed only once as a preprocessing step, it introduces no additional overhead during fine-tuning or inference. To facilitate reproducibility and future research, we will release the decomposed data, including the foreground/background images and captions.

\section{Extended Discussion}
\subsection{Figure-Ground Segregation}
Figure-ground segregation—the process by which the visual system partitions a scene into foreground objects (figures) and background context (ground)—is a fundamental operation in visual perception. Neurophysiological studies have established that this process engages a distributed network of cortical areas with distinct but complementary roles. At the earliest stage of cortical processing, neurons in primary visual cortex (V1) respond significantly more strongly to texture elements belonging to a figure than to identical elements in the background, with this enhancement emerging through contextual modulation that places local features into their fully evaluated perceptual context~\cite{lamme1995segragation}. This figure-ground modulation in V1 is not purely feedforward; rather, it is substantially shaped by feedback from higher visual areas. Recent work demonstrates that feedback from area V4 to V1 comprises dissociable facilitatory and inhibitory components—enhancing foreground representation while suppressing background signals—and that this feedback is necessary for coherent figure-ground organization~\cite{xin_central_2025,doi:10.1126/sciadv.add2498}. At the population level, neurons in V4 exhibit figure-ground-dependent modulation, and local contour features such as curvature, closure, and parallelism modulate these neural responses in a way that correlates strongly with human perceptual judgments of figure-ground organization~\cite{SHISHIKURA2025106821}. The anatomical basis of this feedback is further supported by findings that border-ownership tuned V4 cells send direction-specific feedback to V1, with cells preferring the figure side providing positive feedback and those preferring the opposite side providing negative feedback~\cite{jeurissen_border-ownership_2024}. Computational models have formalized these observations, showing that figure-ground segregation can be achieved through nonlocal processes that integrate multi-directional cues and feedback from higher areas with larger receptive fields, without relying solely on local image contours~\cite{DIMICCOLI2016308}. Critically, this principle of foreground-background separation is not confined to biological vision: evidence from both human visual cortex and deep convolutional neural networks indicates that both systems prioritize the segregation of objects from their backgrounds to perform object categorization~\cite{10460509}. Taken together, these findings suggest that explicit foreground-background decomposition provides a robust and biologically grounded structural prior for visual scene understanding. This divide-and-conquer principle—decomposing a complex whole into manageable parts—is echoed in other domains as well: for instance, cooperative coevolution frameworks for large-scale optimization also achieve superior performance by decomposing high-dimensional problems into heterogeneous subproblems and solving them with specialized strategies~\cite{qiu2026learning}.

\subsection{Decomposition Analysis on DOCCI and DCI}
\label{sec:decomp_analysis}

We further analyze dataset-level characteristics that may influence the effectiveness of our collaborative decomposition and discriminative alignment. As shown in Tab.~\ref{tab:dataset_comparison}, DOCCI and DCI exhibit notable differences in both caption length and the distribution of foreground descriptions.

DOCCI contains \(9,647\) training samples, while DCI contains \(5,806\) training samples, making DOCCI the larger dataset. The average original caption lengths are \(122.26\) words for DOCCI and \(131.67\) words for DCI, indicating that DCI captions are slightly longer on average. After decomposition, the average foreground caption length in DOCCI is \(67.96\) words and the average background caption length is \(52.27\) words, summing to \(120.23\) words, which is slightly less than the original \(122.26\) words. Similarly, for DCI, the foreground and background caption lengths are \(62.16\) and \(67.54\) words, summing to \(129.70\) words, compared to the original \(131.67\) words. This consistent pattern—where the sum of decomposed parts is slightly smaller than the original length—provides quantitative evidence that the MLLM faithfully extracts and reorganizes content from the original caption without introducing new information, as the small discrepancy is naturally attributable to the removal of non-semantic connectives and redundant modifiers during decomposition.

Notably, the proportion of foreground captions with fewer than \(15\) words is \(0.8\%\) for DOCCI versus \(14.5\%\) for DCI, revealing that DCI contains a substantially larger fraction of samples where the foreground description is overly brief or lacks sufficient semantic detail. To illustrate this concretely, consider a typical DCI sample where the foreground caption reads simply \textit{"The front of a lingerie store named LA PERLA."} (11 words), while the corresponding background caption contains 63 words describing the storefront, signage, surrounding architecture, and street context in detail. This extreme length imbalance is not uncommon in DCI. When the foreground caption consists of only a handful of words, the text feature extracted by CLIP's text encoder carries limited semantic information, offering almost no meaningful supervisory signal for foreground-focused alignment. Consequently, auxiliary losses such as view-wise contrastive losses or cross-view suppression struggle to establish a reliable binding between foreground visual features and foreground text, as the weak text representation provides insufficient guidance for effective cross-modal correspondence.

These statistics suggest that the key challenge in DCI is not the image content or segmentation quality, but rather the caption annotation characteristics. A significant portion of DCI captions contain foreground descriptions that are too short or semantically ambiguous, making it difficult for auxiliary losses—such as view-wise contrastive losses or cross-view suppression—to effectively bind foreground visual features with foreground text, and background visual features with background text. This weak correspondence inevitably compromises the learning of discriminative foreground-background representations.

In contrast, DOCCI exhibits a cleaner separation between foreground and background descriptions, with more detailed and semantically richer foreground captions. This allows our collaborative decomposition and discriminative alignment to more effectively leverage the decomposed views, leading to more pronounced improvements on DOCCI, as observed in the main retrieval results. These findings underscore the importance of high-quality caption annotation for foreground-background decomposition and highlight the robustness of our method across datasets with varying annotation characteristics.

\begin{table}[t]
\centering
\small
\setlength{\tabcolsep}{4pt}
\begin{tabular}{l c c}
\toprule
Dimension & DOCCI & DCI \\
\midrule
Training Samples & 9,647 & 5,806 \\
Avg. Original Caption Length (words) & 122.26 & 131.67 \\
Avg. Foreground Caption Length (words) & 67.96 & 62.16 \\
Avg. Background Caption Length (words) & 52.27 & 67.54 \\
Foreground Captions with $<15$ Words (\%) & 0.8 & 14.5 \\
\bottomrule
\end{tabular}
\caption{Comparison of dataset characteristics between DOCCI and DCI.}
\label{tab:dataset_comparison}
\end{table}

\begin{table*}[t]
\centering
\small
\begin{tabular}{cc cccccc|cccccc}
\toprule
\multirow{2}{*}{Method} & \multirow{2}{*}{Venue}
&\multicolumn{6}{c|}{Train on DOCCI $\rightarrow$ Test on DOCCI}
&\multicolumn{6}{c}{Train on DOCCI $\rightarrow$ Test on DCI} \\
\cmidrule(lr){3-8}\cmidrule(lr){9-14}
& &T@1 & T@3 & T@5
& I@1 & I@3 & I@5 
&T@1 & T@3 & T@5
& I@1 & I@3 & I@5 
 \\
\midrule
Long-CLIP & ECCV24 & 65.80 & 83.92 & 89.65 & 64.51 & 83.35 & 89.12 & 52.03 & 67.53 & 73.49 & 50.83 & 67.18 & 73.79 \\
TULIP & ICLR25 & 77.41 & 92.14 & 95.69 & 76.76 & 91.75 & 95.37 & 58.93 & 72.99 & 78.19 & 60.33 & 75.79 & 81.39 \\
FineLIP   & CVPR25 & 76.67 & 91.69 & 94.98 & 78.08 & 92.16 & 95.41 & 61.78 & 76.04 & 81.44 & 64.83 & 79.19 & 83.44 \\
SmartCLIP & CVPR25 & 79.92 & 93.61 & 96.59 & 78.84 & 92.67 & 95.73 & 68.48 & 79.54 & 84.09 & 67.98 & 80.94 & 85.34 \\
GOAL      & CVPR25 & 84.29 & 95.18 & 97.58 & 82.64 & 94.02 & 97.41 & 69.13 & 80.89 & 85.64 & 67.93 & 80.77 & 85.79 \\
HiMo-CLIP      & AAAI26 & 86.45 & 96.43 & 98.31 & 84.94 & 95.31 & 97.63 & 72.99 & 83.99 & 87.34 & 69.98 & 81.59 & 85.24 \\
StructXLIP & CVPR26 & \underline{87.20} & \underline{96.73} & \underline{98.43} & \underline{85.51} & \underline{95.73} & \underline{97.71} & 71.39 & 82.19 & 86.49 & 71.09 & 83.09 & 86.94 \\
DeBias-CLIP & CVPR26 & 86.73 & 96.24 & 98.08 & 84.94  & 95.51 & 97.59 & \underline{73.79} & \underline{85.49} & \textbf{89.24} & \underline{73.04} & 85.14 & \underline{88.94} \\
\textbf{Ours} & $-$ & \textbf{88.80} & \textbf{97.45} & \textbf{98.59} & \textbf{86.67} & \textbf{96.88} & \textbf{98.29} & \textbf{75.79} & \textbf{86.24} & \underline{89.14} & \textbf{75.49} & \textbf{86.24} & \textbf{89.44} \\
\bottomrule
\end{tabular}
\caption{In-domain and cross-domain retrieval performance using ViT-L/14 backbone. Best results in bold and second best underlined.}
\label{tab:vitl14_retrieval}
\end{table*}

\section{Additional Experiment Results}

\subsection{Training with Larger Backbone}
To verify the scalability of our method, we further conduct experiments using the larger ViT-L/14~\cite{dosovitskiy2021imageworth16x16words} backbone. As shown in Tab.~\ref{tab:vitl14_retrieval}, we report both in-domain (train on DOCCI, test on DOCCI) and cross-domain (train on DOCCI, test on DCI) retrieval performance.

For in-domain retrieval on DOCCI, FBD-CLIP achieves a T@1 of \(88.80\%\) and I@1 of \(86.67\%\), outperforming the previous best methods StructXLIP (\(87.20\%\) and \(85.51\%\)) and DeBias-CLIP (\(86.73\%\) and \(84.94\%\)) by notable margins. The improvements are also consistent on higher recall metrics, with Recall@3 and Recall@5 reaching new state-of-the-art results, demonstrating that our collaborative decomposition and discriminative alignment remain effective even with a larger-capacity encoder.

For cross-domain retrieval, when training on DOCCI and testing on DCI, our method achieves \(75.79\%\) T@1 and \(75.49\%\) I@1, surpassing DeBias-CLIP by \(2.00\%\) and \(2.45\%\), respectively. These results confirm that the generalization benefits of collaborative decomposition and discriminative alignment are not limited to a specific backbone size, and our method scales favorably to larger models. Overall, the ViT-L/14 experiments corroborate the findings from the ViT-B/16 experiments and further validate the robustness and general applicability of our approach.

\begin{table}[t]
\centering
\small
\setlength{\tabcolsep}{1.8pt}
\begin{tabular}{l l ccc|ccc}
\toprule
Dataset & Method
&  T@1 & T@5 & T@10
& I@1 & I@5 & I@10 \\
\midrule
\multirow{5}{*}{COCO}
& CLIP & 32.34 & 56.90 & 67.94 & 35.92 & 61.08 & 71.62 \\
& HiMo-CLIP & 36.34 & 61.42 & 72.26 & 35.92 & 61.14 & 71.86\\
& StructXLIP & \underline{36.46} & 61.64 & 72.56 & \underline{37.62} & 62.58 & 73.12 \\
& DeBias-CLIP & 36.10&\underline{62.10}&\underline{72.66}&\textbf{39.14}&\textbf{64.54}&\textbf{74.76} \\
& \textbf{Ours} & \textbf{37.44}&\textbf{62.64}&\textbf{72.98}&37.60&\underline{63.94}&\underline{74.50} \\
\cmidrule(lr){1-8}
\multirow{5}{*}{Flickr30k}
& CLIP & 12.35 & 63.61 & 75.27 & 16.45 & 62.45 & 76.92 \\
& HiMo-CLIP & \underline{15.42} & \underline{68.95} & 79.25 & 16.61 & 62.78 & 77.30 \\
& StructXLIP & 15.31 & \textbf{69.25} & \textbf{80.41} & \textbf{17.30} & 64.89 & 79.21 \\
& DeBias-CLIP & 14.97	&67.57&	79.15&\underline{17.18}&\textbf{65.48}&\underline{80.06} \\
& \textbf{Ours} &\textbf{15.54}&\underline{69.05}&\underline{79.90}&16.82&\underline{65.40}&\textbf{80.32} \\
\bottomrule
\end{tabular}
\caption{Short-text retrieval performance on COCO and Flickr30k. Methods are fine-tuned DOCCI and evaluated on short-text benchmarks. Best results are bold and second best underlined.}
\label{tab:docci_short_text_retrieval}
\end{table}

\begin{table*}[t]
\centering
\small
\begin{tabular}{l cccccc|cccccc}
\toprule
Method & T@1 & T@3 & T@5 & T@10 & T@25 & T@50 & I@1 & I@3 & I@5 & I@10 & I@25 & I@50\\
\midrule
Long-CLIP     & 58.04 & 78.31 & 84.80 & 91.71 & 96.65 & 98.94 & 58.80 & 78.29 & 84.80 & 91.45 & 96.73 & 98.78\\
Long-CLIP++   & \textbf{61.94} & \textbf{81.29} & \textbf{87.73} & \textbf{93.73} & \textbf{97.90} & \textbf{99.35} & \textbf{60.75} & \textbf{80.90} & \textbf{87.37} & \textbf{92.96} & \textbf{97.63} & \textbf{99.39}\\
\cmidrule(lr){1-13}
FineLIP       & 74.61 & 90.06 & 94.08 & 97.37 & \textbf{99.37} & 99.76 & 73.84 & 90.53 & 94.55 & 97.55 & 99.33 & 99.73\\
FineLIP++     & \textbf{75.75} & \textbf{90.14} & \textbf{94.37} & \textbf{97.78} & 99.35 & \textbf{99.73} & \textbf{76.71} & \textbf{91.63} & \textbf{95.18} & \textbf{97.96} & \textbf{99.51} & \textbf{99.76} \\
\cmidrule(lr){1-13}
SmartCLIP     & 74.63 & 90.14 & 94.61 & 97.71 & 99.45 & 99.82 & 73.10 & 89.57 & 93.63 & 97.24 & \textbf{99.27} & 99.75\\
SmartCLIP++   & \textbf{75.78} & \textbf{91.57} & \textbf{95.39} & \textbf{98.10} & \textbf{99.53} & \textbf{99.84} & \textbf{75.98} & \textbf{91.47} & \textbf{94.71} & \textbf{97.67} & \textbf{99.27} & \textbf{99.80}\\
\cmidrule(lr){1-13}
GOAL          & 78.65 & 93.57 & 96.61 & 98.78 & \textbf{99.67} & \textbf{99.90} & 80.02 & 93.57 & 96.59 & 98.47 & \textbf{99.69} & \textbf{99.90}\\
GOAL++        & \textbf{81.27} & \textbf{94.37} & \textbf{96.88} & \textbf{98.86} & 99.59 & 99.86 & \textbf{80.39} & \textbf{94.04} & \textbf{96.75} & \textbf{98.78} & \textbf{99.69} & 99.88 \\
\cmidrule(lr){1-13}
StructXLIP    & 81.55 & 94.04 & 97.02 & 98.82 & 99.69 & 99.90 & 80.27 & 93.55 & 96.65 & 98.59 & 99.65 & 99.84\\
StructXLIP++  & \textbf{83.24} & \textbf{95.10} & \textbf{97.47} & \textbf{98.96} & \textbf{99.78} & \textbf{99.94} & \textbf{81.73} & \textbf{94.84} & \textbf{97.49} & \textbf{98.98} & \textbf{99.76} & \textbf{99.92} \\
\cmidrule(lr){1-13}
DeBias-CLIP   & 81.12 & 94.57 & 97.22 & 98.90 & 99.63 & 99.92 & 80.57 & 93.69 & 96.47 & 98.65 & 99.69 & \textbf{99.94}\\
DeBias-CLIP++ & \textbf{83.33} & \textbf{94.80} & \textbf{97.35} & \textbf{99.06} & \textbf{99.73} & \textbf{99.94} & \textbf{81.86} & \textbf{94.71} & \textbf{97.16} & \textbf{98.94} & \textbf{99.78} & 99.90 \\
\cmidrule(lr){1-13}
\textbf{Ours} & 84.29 & 95.67 & 97.88 & 99.08 & 99.76 & 99.94 & 83.00 & 95.31 & 97.59 & 99.04 & 99.76 & 99.94 \\
\bottomrule
\end{tabular}
\caption{Plug-and-play performance of FBD-CLIP on DOCCI. ``Method++'' denotes incorporating our auxiliary losses into the baseline method. The last row reports the standalone performance of FBD-CLIP for reference. Best results in each group are bold.}
\label{tab:docci_plug_and_play_full}
\end{table*}

\begin{table*}[t]
\centering
\small
\begin{tabular}{l cccccc|cccccc}
\toprule
Method & T@1 & T@3 & T@5 & T@10 & T@25 & T@50
& I@1 & I@3 & I@5 & I@10 & I@25 & I@50\\
\midrule
Long-CLIP     & 51.48 & 68.48 & 75.14 & 82.84 & 90.05 & 93.65 & 51.78 & 68.98 & 76.14 & 83.09 & 90.15 & 94.20\\
Long-CLIP++   & \textbf{56.08} & \textbf{74.84} & \textbf{81.44} & \textbf{87.29} & \textbf{92.70} & \textbf{95.00} & \textbf{54.08} & \textbf{72.54} & \textbf{79.99} & \textbf{87.04} & \textbf{92.75} & \textbf{95.85}\\
\cmidrule(lr){1-13}
FineLIP       & 66.68 & 80.89 & 85.49 & 90.55 & 94.05 & 96.60 & 67.48 & 81.74 & 86.54 & 91.05	&94.95	&96.75\\
FineLIP++     & \textbf{68.58} & \textbf{81.24} & \textbf{86.54} &\textbf{91.00}	& \textbf{94.65}&\textbf{96.60}	& \textbf{68.38} & \textbf{82.74} & \textbf{87.14} & \textbf{91.75}	& \textbf{95.20} & \textbf{97.40} \\
\cmidrule(lr){1-13}
SmartCLIP     & 69.73 & 82.74 & 86.04 & 90.55&	94.85&	\textbf{97.10}& 69.38 & 83.64 & 87.09 &91.60&	95.85&	\textbf{98.05}\\
SmartCLIP++   & \textbf{71.44} & \textbf{83.99} & \textbf{88.04} & \textbf{91.80}	& \textbf{95.10}&	96.80&\textbf{70.24} & \textbf{85.19} & \textbf{88.94} & \textbf{92.65}	& \textbf{96.55}	&97.90\\
\cmidrule(lr){1-13}
GOAL          & 72.59 & 85.39 & \textbf{89.19} &92.30	&95.20&	97.20 &72.94 & 85.54 & 88.79 & 93.35&	96.50	&98.15\\
GOAL++        & \textbf{73.74} & \textbf{85.64} & 89.04 & \textbf{92.75}&	\textbf{95.65}&	\textbf{97.40}& \textbf{73.99} & \textbf{86.14} & \textbf{90.25}&\textbf{93.85}&	\textbf{96.80}&	\textbf{98.20} \\
\cmidrule(lr){1-13}
StructXLIP          & \textbf{74.64}	&\textbf{86.14}&	\textbf{89.94}&	92.90&	95.75&	97.45&	\textbf{73.89}&	\textbf{85.79}&	89.09&	93.00&	96.40&	97.85\\
StructXLIP++        & 74.14&	86.09&	89.64&	\textbf{93.15}&	\textbf{96.20}&	\textbf{97.85}&	\textbf{73.89}&	85.54&	\textbf{89.39}&	\textbf{93.45}&	\textbf{96.70}&	\textbf{98.00} \\
\cmidrule(lr){1-13}
DeBias-CLIP          & \textbf{75.09}&	\textbf{86.74}&	89.94&	92.90&	95.80	&97.80	&73.54	&86.64	&91.10&	93.70&	\textbf{97.50}	&98.50\\
DeBias-CLIP++        & 74.84&	86.29	&\textbf{90.50}&	\textbf{93.45}&	\textbf{96.45}&	\textbf{98.00}	&\textbf{73.89}	&\textbf{87.04}	&\textbf{91.15}&\textbf{94.70}	&97.30&	\textbf{98.80} \\
\cmidrule(lr){1-13}
\textbf{Ours} & 75.89 & 87.89 & 90.25 & 93.00 & 96.40 & 97.75 & 75.84 & 87.09 & 89.94 & 93.25 & 96.90 & 98.20 \\
\bottomrule
\end{tabular}
\caption{Plug-and-play performance of FBD-CLIP on DCI. ``Method++'' denotes incorporating our auxiliary losses into the baseline method. The last row reports the standalone performance of FBD-CLIP for reference. Best results in each group are bold.}
\label{tab:dci_plug_and_play_full}
\end{table*}

\begin{table}[t]
\centering
\small
\begin{tabularx}{\columnwidth}{X c|c}
\toprule
Setting & T@1 & I@1 \\
\midrule
\multicolumn{3}{l}{\textit{(a) Semantic vs. Random Views}} \\
\midrule
FBD-CLIP & \textbf{75.89} & \textbf{75.84} \\
Random Views & 73.19 (\(\downarrow\) 2.7) & 72.84 (\(\downarrow\) 3.0) \\
\midrule
\multicolumn{3}{l}{\textit{(b) Blur Sensitivity}} \\
\midrule
FBD-CLIP (\(\sigma=20\)) & \textbf{75.89} & \textbf{75.84} \\
\(\sigma=10\) & 75.74 (\(\downarrow\) 0.15) & 75.04 (\(\downarrow\) 0.80) \\
\(\sigma=40\) & 75.19 (\(\downarrow\) 0.70) & 75.34 (\(\downarrow\) 0.50) \\
Hard-masking & 75.39 (\(\downarrow\) 0.5) & 74.69 (\(\downarrow\) 1.15) \\
\bottomrule
\end{tabularx}
\caption{Panel A: Replace foreground/background images with random crops/masking under identical losses; Panel B: Sensitivity of gaussian blur standard deviation \(\sigma\) and comparison with hard-masking. Measured on DCI.}
\label{tab:decomp_ablation}
\end{table}

\subsection{More Short-Text Retrieval Results}
We further evaluate the short-text retrieval performance of models fine-tuned on DOCCI. As shown in Tab.~\ref{tab:docci_short_text_retrieval}, all methods fine-tuned on DOCCI consistently outperform the original CLIP backbone on COCO and Flickr30k, indicating that adapting to dense long captions does not degrade short-text capability. 

Our DOCCI-fine-tuned model achieves competitive performance across most metrics. On COCO, it attains the best T@1 of \(37.44\%\), outperforming DeBias-CLIP (\(36.10\%\)) and StructXLIP (\(36.46\%\)), while remaining on par with the best baselines on other metrics. On Flickr30k, our model achieves the highest T@1 of \(15.54\%\) and competitive Image-to-Text results. Notably, the gains on short-text benchmarks are complemented by our model's substantial improvements on long-text retrieval, where it achieves new state-of-the-art performance. These results demonstrate that our collaborative decomposition and discriminative alignment strategy strengthens representations across different caption lengths, rather than trading off one for the other.

\subsection{Full-Rank Plug-and-Play Performance}
We further evaluate the plug-and-play effectiveness of our method on both DOCCI and DCI datasets, with full-rank retrieval results reported in Tab.~\ref{tab:docci_plug_and_play_full} and Tab.~\ref{tab:dci_plug_and_play_full}, respectively. In these tables, the row labeled ``Ours'' reports the standalone performance of our full framework and is included as a reference for comparison with the baselines and their ``Method++'' variants. Compared to the top-5 results in the main paper, these full-rank tables provide a more comprehensive view of how our auxiliary losses affect retrieval performance across different recall levels.

Similar to the observations in the main paper, incorporating our auxiliary losses consistently improves retrieval performance across most baselines and metrics. On DOCCI, as shown in Tab.~\ref{tab:docci_plug_and_play_full}, every baseline achieves improvements on the vast majority of the 12 reported metrics. In particular, Long-CLIP++ gains \(+3.90\%\) in T@1 and \(+1.95\%\) in I@1 over the original Long-CLIP. FineLIP++, SmartCLIP++, StructXLIP++, and DeBias-CLIP++ all achieve consistent gains across all metrics, with no degradation observed. GOAL++ improves on 9 out of 12 metrics, with only marginal drops at deeper recalls (T@25, T@50, I@50), demonstrating that our method remains effective even for stronger baselines while maintaining stable performance at higher recall levels. The standalone Ours achieves the strongest performance at standard recall levels (R@1, R@3, R@5) and remains competitive at deeper recalls, closely matching the best-performing baselines.

On DCI, as shown in Tab.~\ref{tab:dci_plug_and_play_full}, the improvements are equally pronounced. Long-CLIP++ achieves substantial gains of \(+4.60\%\) in T@1 and \(+2.30\%\) in I@1. FineLIP++ and SmartCLIP++ show consistent improvements across all metrics. GOAL++ improves on 11 out of 12 metrics, with only a marginal drop at T@5. StructXLIP++ and DeBias-CLIP++ exhibit mixed results—some metrics improve while others show slight decreases—but the number of improved metrics substantially outweighs the degraded ones (7 vs. 4 for StructXLIP++, 9 vs. 3 for DeBias-CLIP++). Notably, even when top-1 performance slightly declines, the deeper recall metrics (R@10, R@25, R@50) often improve, indicating that our method enhances ranking quality and overall retrieval robustness. The standalone Ours achieves the best T@1 and T@3, and remains competitive across all deeper recall metrics, further validating the effectiveness of our approach.

Notably, the plug-and-play gains are generally more pronounced on DOCCI than on DCI. As analyzed in Sec.~\ref{sec:decomp_analysis}, a notable portion of DCI captions contain short or semantically ambiguous foreground descriptions (14.5\% fewer than 15 words), which weakens the binding between visual features and their corresponding texts for deep retrieval ranking. This explains why the improvements on DCI at deeper recall levels (R@10, R@25, R@50) are somewhat more modest compared to DOCCI, where the foreground-background separation is cleaner and more semantically informative. Nevertheless, the overall trend remains positive across all baselines and the vast majority of metrics.

These full-rank results, together with the DOCCI plug-and-play experiments, confirm that collaborative decomposition and discriminative alignment serve as a broadly applicable and effective enhancement for CLIP fine-tuning across diverse datasets and baseline methods. While the gains vary across methods and metrics, the overall trend is overwhelmingly positive, with improved metrics consistently outnumbering degraded ones, validating the plug-and-play nature of our approach.

\subsection{Random Views \& Blur Sensitivity}

Tab.~\ref{tab:decomp_ablation} analyzes the impact of semantic decomposition and background generation strategies. We report T@1 and I@1 results on DCI.

\textbf{Semantic vs. Random Views (Panel a).} To verify that the gains stem from visual-textual semantic correspondence rather than merely from multi-view training, we replace the foreground and background images with content-agnostic random crops/masks, keeping the text and losses unchanged. This random control leads to notable drops of 2.7\% (T@1) and 3.0\% (I@1), demonstrating the necessity of aligning textual semantics with their corresponding visual views.

\textbf{Blur Sensitivity (Panel b).} Our model is robust to the Gaussian blur parameter \(\sigma\), with performance varying marginally across a wide range (\(\sigma \in \{10, 20, 40\}\)), and \(\sigma=20\) yielding the best results. Furthermore, compared to Gaussian blurring, directly applying hard-masking to the foreground causes a slight performance drop. This indicates that preserving the coarse-grained semantic relationship between foreground and background (e.g., spatial occupancy and low-level statistics) is beneficial for scene understanding.

\subsection{Sensitivity Analysis on \((w_{\min}, w_{\max})\)}
We further analyze the impact of the clipping range for the adaptive weighting mechanism. As shown in Tab.~\ref{tab:sensitivity_w}, applying clipping with various ranges consistently improves retrieval performance compared to the unclipped baseline (\(-\)). Among all tested configurations, the combination of \((0.8, 1.2)\) achieves the most balanced and competitive performance across both datasets and retrieval directions. In particular, it yields the highest T@1 on DCI (\(75.89\%\)) and the highest I@1 on DOCCI (\(83.00\%\)), while maintaining strong results on higher recall metrics. These findings demonstrate that a moderate clipping range effectively stabilizes the adaptive weighting mechanism, preventing extreme weights from disrupting training while preserving sample-wise saliency modulation for discriminative alignment.

\subsection{Ablation on Decomposers}
We conduct ablation studies to verify that FBD-CLIP does not rely on a specific foreground segmentation model or MLLM for decomposition. As shown in Tab.~\ref{tab:separation_methods}, we replace RMBG-2.0 with BiRefNet~\cite{BiRefNet} for visual decomposition, and Qwen3.5-122B-A10B with CLIP ViT-B/16~\cite{radford2021learning} and InternVL3.5-38B~\cite{wang2025internvl35advancingopensourcemultimodal} for textual decomposition.

For visual decomposition, RMBG-2.0 consistently outperforms BiRefNet across all metrics, achieving \(84.29\%\) T@1 on DOCCI and \(75.89\%\) T@1 on DCI, while BiRefNet attains \(83.71\%\) and \(75.64\%\), respectively. Despite the slight performance gap (approximately \(0.5\%\)), BiRefNet still yields competitive results, indicating that FBD-CLIP remains effective with different segmentation backbones.

For textual decomposition, Qwen3.5-122B-A10B achieves the best overall performance. CLIP ViT-B/16 operates by splitting the original caption into clauses using punctuation (commas and periods), then computing cosine similarity between each clause and the foreground/background image embeddings; each clause is assigned to the side with higher similarity, and all assigned clauses are concatenated to form the final foreground and background descriptions. Notably, despite being a much lighter model without dedicated multimodal training, CLIP ViT-B/16 achieves highly competitive results, with only a modest gap of \(0.80\%\) in T@1 on DOCCI and \(1.05\%\) in T@1 on DCI compared to the best-performing Qwen3.5. This demonstrates that even a simple, training-free decomposition strategy can effectively support our framework. InternVL3.5-38B, which follows the same prompt structure as Qwen3.5-122B-A10B, delivers results closely matching those of Qwen3.5, with only a minor drop in T@1 (\(0.66\%\) on DOCCI, \(0.40\%\) on DCI). These results confirm that FBD-CLIP's effectiveness is not tied to a specific decomposition model, and the framework generalizes well across different visual and textual separation backbones.

\begin{table*}[t]
\centering
\small
\begin{tabular}{c cccccc|cccccc}
\toprule
\multirow{2}{*}{\((w_{\min}, w_{\max})\)}
& \multicolumn{6}{c|}{DOCCI}
& \multicolumn{6}{c}{DCI} \\
\cmidrule(lr){2-7} \cmidrule(lr){8-13}
& T@1 & T@3 & T@5
& I@1 & I@3 & I@5 
&T@1 & T@3 & T@5
& I@1 & I@3 & I@5 \\
\midrule
-- & 83.86 & 95.63 & 97.78 & 82.45 & 95.33 & 97.76 & 74.64 & 86.79 & 89.94 & 74.64 & 86.64 & 90.00 \\
(0.5, 2.0) & \textbf{84.57} & \textbf{95.73} & \textbf{97.88} & 82.47 & 95.37 & 97.67 & 75.69 & 87.64 & 90.40 & 75.69 & 87.04 & \textbf{90.50}\\
(0.7, 1.3) & 84.35 & 95.65 & 97.75 & 82.67 & 95.18 & 97.43 & 75.74 & 87.04 & \textbf{90.50} & 75.39 & 86.89 & 89.94\\
(0.8, 1.2) & 84.29 & 95.67 & 97.88 & \textbf{83.00} & 95.31 & 97.59 & \textbf{75.89} & \textbf{87.89} & 90.25 & \textbf{75.84} & \textbf{87.09} & 89.94 \\
(0.9, 1.1) & 84.08 & 95.43 & 97.67 & 82.69 & \textbf{95.47} & \textbf{97.78} & 75.79 & 87.39 & 90.20 & 74.89 & 86.74 & 90.35\\
\bottomrule
\end{tabular}
\caption{Sensitivity analysis of the clipping range \((w_{\min}, w_{\max})\) on DOCCI and DCI datasets. ``--'' denotes the unclipped baseline. Best results are bold.}
\label{tab:sensitivity_w}
\end{table*}

\begin{table*}[t]
\centering
\small
\setlength{\tabcolsep}{4.5pt} 
\begin{tabular}{c ccc ccc|ccc ccc}
\toprule
\multirow{2}{*}{Method} & \multicolumn{6}{c|}{DOCCI} & \multicolumn{6}{c}{DCI} \\
\cmidrule(lr){2-7} \cmidrule(lr){8-13}
& T@1 & T@3 & T@5 & I@1 & I@3 & I@5 & T@1 & T@3 & T@5 & I@1 & I@3 & I@5 \\
\midrule
\multicolumn{13}{l}{\textit{(a) Visual Decomposition}} \\
\midrule
BiRefNet          & 83.71 & 95.27 & 97.82 & 82.22 & 95.29 & 97.57 & 75.64 & 86.69 & 89.49 & 74.84 & 86.24 & 89.59 \\
RMBG2.0           & \textbf{84.29} & \textbf{95.67} & \textbf{97.88} & \textbf{83.00} & \textbf{95.31} & \textbf{97.59} & \textbf{75.89} & \textbf{87.89} & \textbf{90.25} & \textbf{75.84} & \textbf{87.09} & \textbf{89.94} \\
\midrule
\multicolumn{13}{l}{\textit{(b) Textual Decomposition}} \\
\midrule
CLIP ViT/B-16     & 83.49 & 95.10 & 97.65 & 81.94 & 94.63 & 97.33 & 74.84 & 86.69 & 90.05 & 74.39 & 86.04 & 90.10 \\
InternVL3.5-38B   & 83.63 & 95.37 & 97.80 & 82.78 & 95.22 & 97.47 & 75.49 & 86.69 & 89.54 & 74.54 & 86.84 & \textbf{90.35} \\
Qwen3.5-122B-A10B & \textbf{84.29} & \textbf{95.67} & \textbf{97.88} & \textbf{83.00} & \textbf{95.31} & \textbf{97.59} & \textbf{75.89} & \textbf{87.89} & \textbf{90.25} & \textbf{75.84} & \textbf{87.09} & 89.94 \\
\bottomrule
\end{tabular}
\caption{Ablation on different visual and textual decomposition models. We replace RMBG-2.0 with BiRefNet for visual decomposition, and Qwen3.5-122B-A10B with CLIP ViT-B/16 and InternVL3.5-38B for textual decomposition. Best results in each group are bold.}
\label{tab:separation_methods}
\end{table*}

\begin{table}[t]
\centering
\resizebox{\columnwidth}{!}{
\begin{tabular}{l c c c}
\toprule
Stage & Trigger Rate of \(m\) & \(\operatorname{sim}(I_{\mathrm{fg}},T_{\mathrm{bg}})\) & \(\operatorname{sim}(I_{\mathrm{bg}},T_{\mathrm{fg}})\) \\
\midrule
Initial & 100.00\% & 0.264 & 0.321 \\
Epoch 1  & 33.34\%  & 0.131 & 0.135 \\
Epoch 10 & 11.64\%  & 0.088 & 0.107 \\
\bottomrule
\end{tabular}
}
\caption{Evolution of cross-view similarity and trigger rates on DOCCI across different training stages.}
\label{tab:docci_m_trigger}
\end{table}

\begin{table*}[t]
\centering
\setlength{\tabcolsep}{3pt}
\resizebox{\textwidth}{!}{
\begin{tabular}{l c | ccc | ccc | ccc | ccc | ccc | ccc}
\toprule
\multirow{2}{*}{Group} & \multirow{2}{*}{\(n\)} 
& \multicolumn{3}{c|}{T@1} & \multicolumn{3}{c|}{T@3} & \multicolumn{3}{c|}{T@5} 
& \multicolumn{3}{c|}{I@1} & \multicolumn{3}{c|}{I@3} & \multicolumn{3}{c}{I@5} \\
\cmidrule(lr){3-5} \cmidrule(lr){6-8} \cmidrule(lr){9-11} \cmidrule(lr){12-14} \cmidrule(lr){15-17} \cmidrule(lr){18-20}
& & \textbf{Ours} & DeBias & \(\Delta\) 
& \textbf{Ours} & DeBias & \(\Delta\) 
& \textbf{Ours} & DeBias & \(\Delta\) 
& \textbf{Ours} & DeBias & \(\Delta\) 
& \textbf{Ours} & DeBias & \(\Delta\) 
& \textbf{Ours} & DeBias & \(\Delta\) \\
\midrule
\multicolumn{20}{l}{\textit{(a) Element Density Bins}} \\
\midrule
1--8   & 361  
& \textbf{72.9} & 71.7 & \(\uparrow\) 1.1 & \textbf{91.4} & 88.9 & \(\uparrow\) 2.5 & \textbf{95.6} & 93.4 & \(\uparrow\) 2.2 
& \textbf{75.6} & 75.3 & \(\uparrow\) 0.3 & \textbf{91.7} & 90.9 & \(\uparrow\) 0.8 & \textbf{95.3} & 94.7 & \(\uparrow\) 0.6 \\
9--11  & 1017 
& \textbf{79.9} & 74.1 & \(\uparrow\) 5.8 & \textbf{93.9} & 92.1 & \(\uparrow\) 1.8 & \textbf{97.0} & 96.0 & \(\uparrow\) 1.0 
& \textbf{79.0} & 75.8 & \(\uparrow\) 3.1 & \textbf{93.9} & 91.2 & \(\uparrow\) 2.8 & \textbf{96.8} & 94.4 & \(\uparrow\) 2.4 \\
12--14 & 1442 
& \textbf{85.0} & 82.2 & \(\uparrow\) 2.8 & \textbf{96.3} & 95.9 & \(\uparrow\) 0.4 & 98.1 & \textbf{98.2} & \(\downarrow\) 0.1 
& \textbf{82.9} & 82.2 & \(\uparrow\) 0.8 & \textbf{96.0} & 94.2 & \(\uparrow\) 1.8 & \textbf{97.7} & 97.3 & \(\uparrow\) 0.4 \\
15+    & 2280 
& \textbf{87.7} & 85.0 & \(\uparrow\) 2.6 & \textbf{96.7} & 95.7 & \(\uparrow\) 1.0 & \textbf{98.4} & 97.8 & \(\uparrow\) 0.7 
& \textbf{85.9} & 82.5 & \(\uparrow\) 3.4 & \textbf{96.2} & 94.9 & \(\uparrow\) 1.3 & \textbf{98.3} & 97.1 & \(\uparrow\) 1.1 \\
\midrule
\multicolumn{20}{l}{\textit{(b) Element Types}} \\
\midrule
Count    & 3014 
& \textbf{84.9} & 81.9 & \(\uparrow\) 3.0 & \textbf{96.0} & 95.0 & \(\uparrow\) 1.0 & \textbf{98.0} & 97.5 & \(\uparrow\) 0.5 
& \textbf{83.2} & 80.3 & \(\uparrow\) 2.9 & \textbf{95.5} & 93.9 & \(\uparrow\) 1.6 & \textbf{97.7} & 96.6 & \(\uparrow\) 1.1 \\
Color    & 4963 
& \textbf{84.7} & 81.5 & \(\uparrow\) 3.2 & \textbf{95.9} & 94.8 & \(\uparrow\) 1.1 & \textbf{98.0} & 97.4 & \(\uparrow\) 0.6 
& \textbf{83.3} & 80.9 & \(\uparrow\) 2.4 & \textbf{95.5} & 93.8 & \(\uparrow\) 1.7 & \textbf{97.7} & 96.5 & \(\uparrow\) 1.2 \\
Material & 3318 
& \textbf{86.1} & 83.4 & \(\uparrow\) 2.7 & \textbf{96.1} & 95.3 & \(\uparrow\) 0.8 & \textbf{98.1} & 97.6 & \(\uparrow\) 0.5 
& \textbf{84.8} & 82.5 & \(\uparrow\) 2.3 & \textbf{95.8} & 94.6 & \(\uparrow\) 1.2 & \textbf{97.8} & 97.0 & \(\uparrow\) 0.8 \\
Texture  & 778  
& \textbf{84.7} & 82.3 & \(\uparrow\) 2.4 & \textbf{95.2} & 94.2 & \(\uparrow\) 1.0 & \textbf{98.2} & 97.7 & \(\uparrow\) 0.5 
& \textbf{83.9} & 79.7 & \(\uparrow\) 4.2 & \textbf{95.4} & 93.2 & \(\uparrow\) 2.2 & \textbf{97.4} & 95.8 & \(\uparrow\) 1.7 \\
Size     & 3583 
& \textbf{84.0} & 80.7 & \(\uparrow\) 3.3 & \textbf{95.5} & 94.5 & \(\uparrow\) 1.0 & \textbf{97.8} & 97.3 & \(\uparrow\) 0.5 
& \textbf{82.7} & 79.6 & \(\uparrow\) 3.1 & \textbf{95.1} & 93.7 & \(\uparrow\) 1.5 & \textbf{97.5} & 96.6 & \(\uparrow\) 0.9 \\
Spatial  & 5054 
& \textbf{84.4} & 81.1 & \(\uparrow\) 3.3 & \textbf{95.7} & 94.6 & \(\uparrow\) 1.1 & \textbf{97.9} & 97.2 & \(\uparrow\) 0.7 
& \textbf{82.9} & 80.5 & \(\uparrow\) 2.4 & \textbf{95.4} & 93.7 & \(\uparrow\) 1.7 & \textbf{97.6} & 96.5 & \(\uparrow\) 1.1 \\
OCR      & 1512 
& \textbf{89.8} & 87.4 & \(\uparrow\) 2.4 & \textbf{97.8} & 96.5 & \(\uparrow\) 1.3 & \textbf{98.9} & 98.1 & \(\uparrow\) 0.7 
& \textbf{87.2} & 85.4 & \(\uparrow\) 1.7 & \textbf{97.2} & 95.6 & \(\uparrow\) 1.6 & \textbf{98.6} & 97.6 & \(\uparrow\) 1.1 \\
Action   & 3423 
& \textbf{85.0} & 82.0 & \(\uparrow\) 3.0 & \textbf{95.9} & 95.1 & \(\uparrow\) 0.8 & \textbf{98.0} & 97.8 & \(\uparrow\) 0.3 
& \textbf{83.6} & 81.2 & \(\uparrow\) 2.5 & \textbf{95.9} & 94.1 & \(\uparrow\) 1.8 & \textbf{98.1} & 96.8 & \(\uparrow\) 1.2 \\
Lighting & 2539 
& \textbf{84.2} & 81.8 & \(\uparrow\) 2.4 & \textbf{95.9} & 94.8 & \(\uparrow\) 1.1 & \textbf{97.9} & 97.4 & \(\uparrow\) 0.5 
& \textbf{82.2} & 79.9 & \(\uparrow\) 2.3 & \textbf{95.4} & 93.3 & \(\uparrow\) 2.0 & \textbf{97.6} & 96.6 & \(\uparrow\) 1.0 \\
\midrule
\multicolumn{20}{l}{\textit{(c) Scene Complexity}} \\
\midrule
Complex & 2624 
& \textbf{85.2} & 82.3 & \(\uparrow\) 2.9 
& \textbf{96.0} & 94.6 & \(\uparrow\) 1.4 
& \textbf{98.0} & 97.0 & \(\uparrow\) 1.0 
& \textbf{83.7} & 80.4 & \(\uparrow\) 3.2 
& \textbf{95.5} & 93.5 & \(\uparrow\) 2.0 
& \textbf{97.6} & 96.4 & \(\uparrow\) 1.2 \\
Salient & 126 
& \textbf{83.3} & 77.8 & \(\uparrow\) 5.6 
& \textbf{95.2} & 92.1 & \(\uparrow\) 3.2 
& 97.6 & 97.6 & 0.0 
& \textbf{86.5} & 84.1 & \(\uparrow\) 2.4 
& \textbf{96.0} & 95.2 & \(\uparrow\) 0.8 
& \textbf{97.6} & 96.0 & \(\uparrow\) 1.6 \\
\bottomrule
\end{tabular}
}
\caption{Performance comparison on DOCCI grouped by (a) element density bins, (b) element types, and (c) scene complexity. \(\Delta\) represents the absolute performance gain of FBD-CLIP over DeBias-CLIP, with \(\uparrow\) and \(\downarrow\) indicating an increase or decrease, respectively. Best results in each comparison are bold.}
\label{tab:element_analysis}
\end{table*}

\begin{table}[t]
\centering
\small
\begin{tabular*}{\columnwidth}{@{\extracolsep{\fill}} l c c c c @{}}
\toprule
Method & \makecell{DOCCI \\ T@1} & \makecell{DCI \\ I@1} & \makecell{DOCCI \(\to\) DCI \\ T@1} & \makecell{DOCCI \\ \(R_{\mathrm{fg}}\)} \\
\midrule
Full & \textbf{84.52} & \textbf{75.24} & \textbf{69.46} & \textbf{2.08} \\
w/o \(\mathcal{L}_{\mathrm{cross}}\) & 83.86 & 74.54 & 67.11 & 1.28 \\
\midrule
\(\Delta\) & \(\downarrow 0.66\) & \(\downarrow 0.70\) & \(\downarrow 2.35\) & \(\downarrow 0.80\) \\
\bottomrule
\end{tabular*}
\caption{Additional ablation study on cross-view suppression. The first row indicates the version with only view-wise contrastive losses, while the second row represents our full FBD-CLIP. Results are averaged over 3 seeds, best results are bold.}
\label{tab:additional_ablation_cross_view}
\end{table}

\begin{figure}[t]
\centering
\includegraphics[width=\columnwidth]{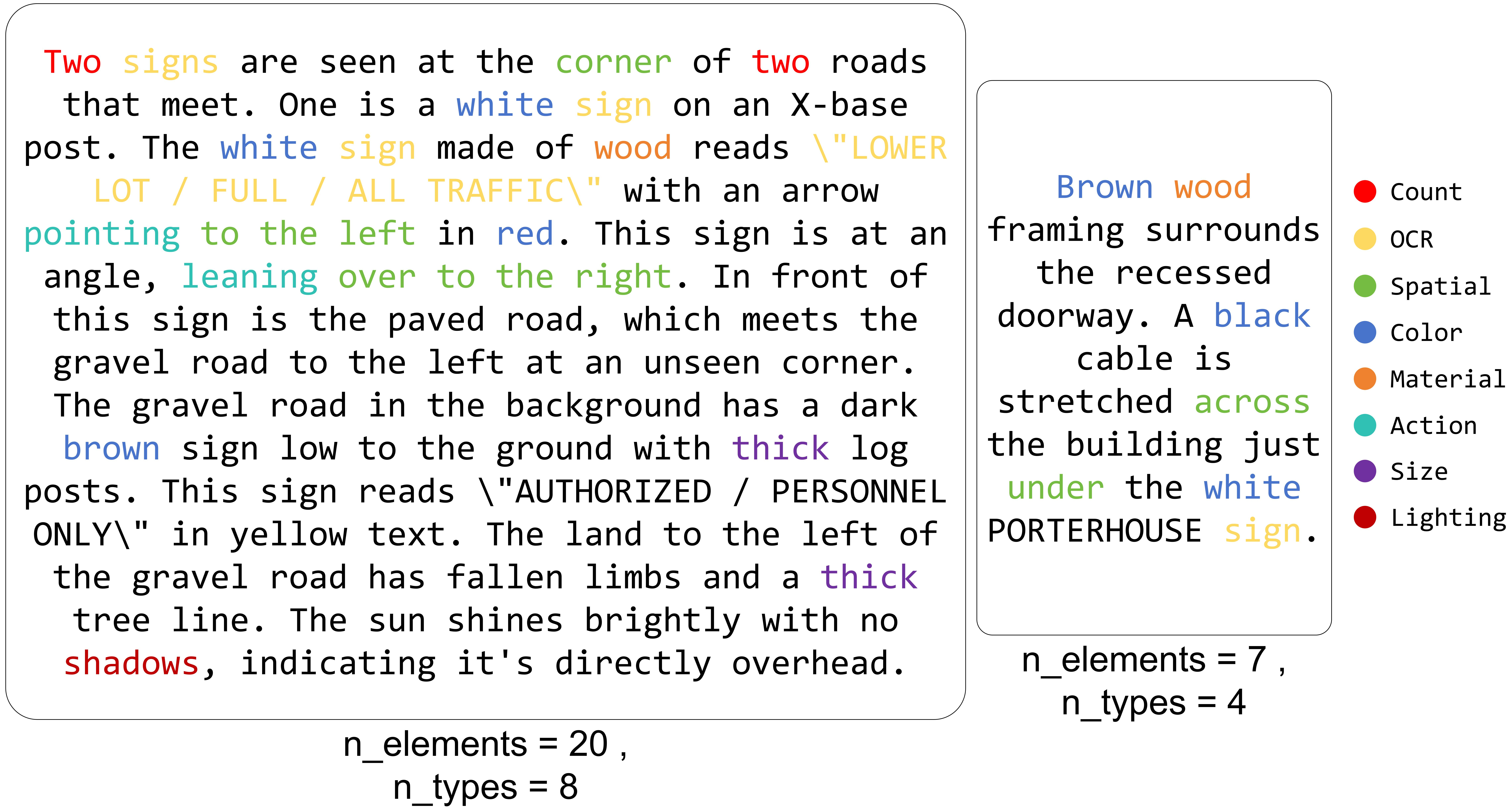}
\caption{Examples of element-level annotation. Two long-text captions are parsed into predefined visual element categories, highlighted with distinct colors. The total number of extracted elements (n\_elements) and unique categories (n\_types) for each caption are reported below.}
\label{fig:caption_breakdown}
\end{figure}

\begin{figure*}[t]
\centering
\includegraphics[width=\textwidth]{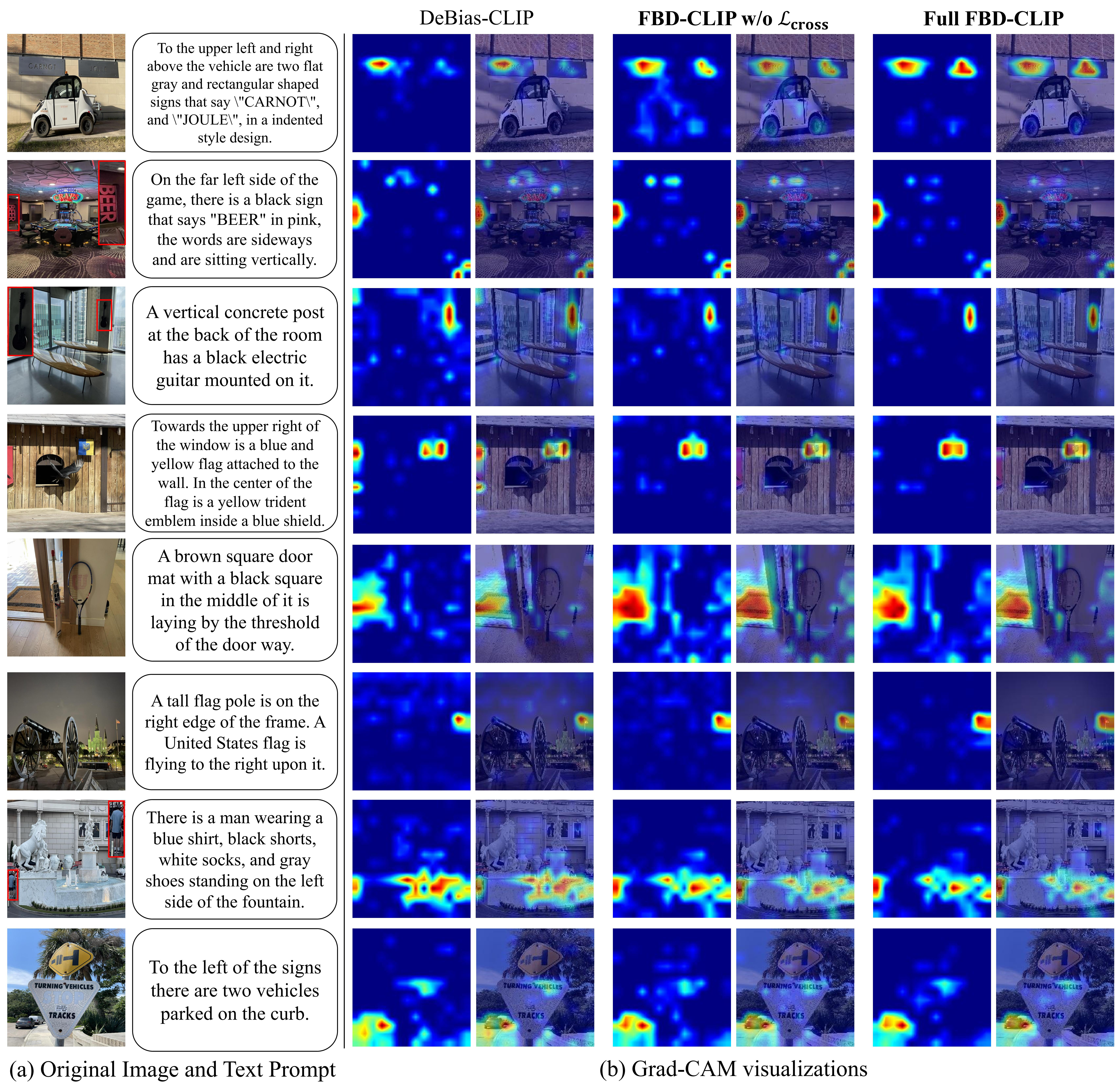}
\caption{
Additional Grad-CAM~\cite{selvaraju2017grad} comparisons among DeBias-CLIP, FBD-CLIP w/o \(\mathcal{L}_{\mathrm{cross}}\), and the full FBD-CLIP on eight separate image-query pairs. Best viewed in color and zoomed in.
}
\label{fig:gradcam_supp}
\end{figure*}

\subsection{Training Dynamics of Cross-View Suppression}
As shown in Tab.~\ref{tab:docci_m_trigger}, the cross-view suppression exhibits clear training dynamics. At the initial stage, the mean cross-view similarities are both above 0.2 (0.264 and 0.321), causing the margin \(m\) (set to 0.2) to be triggered for 100\% of the samples. This indicates that the foreground and background representations are heavily entangled before fine-tuning. After the first epoch, the trigger rate drops sharply to 33.34\%, accompanied by a significant decrease in the mean similarities to around 0.13. By the 10th epoch, the cross-view similarities further drop to approximately 0.1 (0.088 and 0.107), and the trigger rate is reduced to 11.64\%. This rapid decline demonstrates that our cross-view suppression effectively forces the model to disentangle foreground and background representations. Ultimately, the remaining 11.64\% of samples represent challenging hard cases, where the foreground and background inherently share highly overlapping visual semantics or complex spatial relationships.

\subsection{More Grad-CAM Visualizations}
\label{sec:more_gradcam}
We provide additional Grad-CAM~\cite{selvaraju2017grad} visualizations in Fig.~\ref{fig:gradcam_supp} to further illustrate the qualitative differences among the best-performing baseline DeBias-CLIP, the FBD-CLIP variant without cross-view suppression (w/o \(\mathcal{L}_{\text{cross}}\)), and our full FBD-CLIP. The figure presents eight representative image-query pairs, each with a text prompt that describes multiple scene components distributed across both foreground and background regions. These examples cover a diverse set of visual concepts and semantic relationships, ranging from isolated objects to complex interactions between multiple scene elements.

For each example, DeBias-CLIP produces relatively scattered and unfocused attention maps that often fail to cover the described regions. When employing FBD-CLIP with only \(\mathcal{L}_{\text{org}}\), \(\mathcal{L}_{\text{fg}}\), and \(\mathcal{L}_{\text{bg}}\) (i.e., w/o \(\mathcal{L}_{\text{cross}}\)), the attention maps become more concentrated compared to DeBias-CLIP. However, compared to the full FBD-CLIP, this variant still tends to attend to excessive noisy regions beyond the target objects, and sometimes yields only partial and incomplete attention on the target objects.

In contrast, the full FBD-CLIP exhibits significantly more focused and spatially accurate activations, tightly aligning with the queried scene components. It not only precisely localizes the target objects (e.g., the guitar in the third row and the flag in the fourth row) but also comprehensively covers all described elements simultaneously without being confused by irrelevant context. Overall, these progressive visual improvements substantiate the complementary roles of our two core designs. The view-wise contrastive losses (\(\mathcal{L}_{\text{org}}\), \(\mathcal{L}_{\text{fg}}\), and \(\mathcal{L}_{\text{bg}}\)) establish robust multimodal alignments and significantly improve the localization compared to the baseline. Building upon this, the cross-view suppression further forces the model to explicitly disentangle foreground and background, eliminating the remaining background noise. Together, they enable finer-grained and more robust visual-textual grounding in dense-caption scenarios.

\begin{figure*}[t]
\centering
\includegraphics[width=\textwidth]{Figures/figure6_supp.jpg}
\caption{Qualitative examples of collaborative decomposition. (a) Foreground image (cropped foreground region) and background image (foreground-blurred). (b) Decomposed foreground and background textual descriptions. The MLLM reliably partitions and reorganizes the original caption into coherent component descriptions without introducing hallucinated content.}
\label{fig:decomp_samples}
\end{figure*}

\subsection{Element- and Scene-level Breakdown}
\label{sec:element}
To further validate the superior scene understanding capability of FBD-CLIP, we annotate each caption in test set with 9 element categories using fixed, auditable lexicons (count, color, material, texture, size, spatial relation, in-image text, action/pose, and lighting); each category is capped at 4 mentions, and the element count is the sum of matched mentions. Fig.~\ref{fig:caption_breakdown} illustrates two examples of this annotation process, demonstrating how rich visual elements are captured and categorized within dense captions.

Tab.~\ref{tab:element_analysis} panel (a) and (b) present a comprehensive breakdown of performance across different element density bins and element types, FBD-CLIP consistently outperforms the strongest baseline, DeBias-CLIP, across the vast majority of these fine-grained categories. In Panel (a), regardless of how densely packed the visual elements are, our model maintains clear advantages across nearly all recall metrics. The consistent positive gains (\(\uparrow\)), particularly in moderate-to-high density bins (e.g., a notable \(+5.8\%\) gain in T@1 for the 9-11 density bin), indicate that our discriminative alignment effectively resolves the information entanglement caused by complex scenes. In Panel (b), a similar pattern is observed across all visual element types. Whether for fundamental attributes (e.g., color, size), spatial layouts (spatial relation), or complex semantics (action/pose, OCR), FBD-CLIP achieves robust and consistent improvements over DeBias-CLIP. 

\begin{table}[t]
\centering
\small
\setlength{\tabcolsep}{4pt} 
\resizebox{\columnwidth}{!}{
\begin{tabular}{c  ccc | ccc}
\toprule
\multirow{2}{*}{Element Category} & \multicolumn{3}{c|}{T@1} & \multicolumn{3}{c}{I@1} \\
\cmidrule(lr){2-4} \cmidrule(lr){5-7}
& Full & w/o & \(\Delta\) & Full & w/o & \(\Delta\) \\
\midrule
Count    & \textbf{84.9} & 84.7 & \(\downarrow\) 0.2 & \textbf{83.2} & 82.2 & \(\downarrow\) 1.0 \\
Color    & \textbf{84.7} & 84.3 & \(\downarrow\) 0.4 & \textbf{83.3} & 82.5 & \(\downarrow\) 0.8 \\
Material & \textbf{86.1} & 85.9 & \(\downarrow\) 0.2 & \textbf{84.8} & 84.0 & \(\downarrow\) 0.8 \\
Texture  & \textbf{84.7} & 83.7 & \(\downarrow\) 1.0 & \textbf{83.9} & 83.4 & \(\downarrow\) 0.5 \\
Size     & \textbf{84.0} & 83.7 & \(\downarrow\) 0.3 & \textbf{82.7} & 81.6 & \(\downarrow\) 1.1 \\
Spatial  & \textbf{84.4} & 84.1 & \(\downarrow\) 0.3 & \textbf{82.9} & 82.1 & \(\downarrow\) 0.9 \\
OCR      & \textbf{89.8} & 89.3 & \(\downarrow\) 0.5 & \textbf{87.2} & 85.9 & \(\downarrow\) 1.3 \\
Action   & \textbf{85.0} & 84.5 & \(\downarrow\) 0.4 & \textbf{83.6} & 82.7 & \(\downarrow\) 1.0 \\
Lighting & \textbf{84.2} & 83.7 & \(\downarrow\) 0.6 & \textbf{82.2} & 80.9 & \(\downarrow\) 1.3 \\
\bottomrule
\end{tabular}
}
\caption{Impact of cross-view suppression across different visual element categories on DOCCI. ``Full'' is our complete FBD-CLIP, and ``w/o'' denotes the model without \(\mathcal{L}_{\mathrm{cross}}\). \(\Delta\) denotes the performance drop when removing \(\mathcal{L}_{\mathrm{cross}}\).}
\label{tab:ablation_cross_element}
\end{table}

We further define text-side scene complexity using two metrics: (1) the total count of object nouns without an upper bound per caption, covering 10 predefined categories (e.g., people, animals, vehicles, nature), and (2) the number of distinct spatial-relation phrases, drawn from a predefined set of 29 terms (e.g., left, right, above, in front of). Based on these metrics, we extract two specific subsets from the test set to represent extreme scenarios: \textit{clutter scenes}, defined as having \(>8\) object nouns and \(\ge3\) spatial relations, and \textit{salient-object scenes}, defined as having \(\le3\) object nouns and \(\le2\) spatial relations. 

As shown in panel (c) of Tab.~\ref{tab:element_analysis}, FBD-CLIP consistently outperforms DeBias-CLIP in both scenarios. For clutter scenes (\(n=2624\)), FBD-CLIP achieves notable gains of \(2.9\%\) in T@1 and \(3.2\%\) in I@1. This demonstrates its strong capability to disentangle multiple entangled elements and align them accurately with highly dense textual descriptions. More strikingly, for salient-object scenes (\(n=126\)), our method yields a substantial improvement of \(5.6\%\) in T@1. This indicates that even when the textual query is concise and focuses solely on a few salient objects, FBD-CLIP maintains superior cross-modal alignment precision.

Overall, the consistent improvements across all three panels—spanning varying element densities, diverse element types, and different levels of scene complexity—jointly validate the superior scene understanding capability of FBD-CLIP.

\subsection{Additional Ablation on Cross-View Suppression}

To further demonstrate the effectiveness of our cross-view suppression, we conduct additional ablation studies from both macro and fine-grained perspectives. 

We first evaluate the overall impact of removing the cross-view suppression loss (\(\mathcal{L}_{\mathrm{cross}}\)), retaining only \(\mathcal{L}_{\mathrm{org}}\), \(\mathcal{L}_{\mathrm{fg}}\), and \(\mathcal{L}_{\mathrm{bg}}\). As shown in Tab.~\ref{tab:additional_ablation_cross_view}, the results (averaged over three random seeds) indicate that incorporating \(\mathcal{L}_{\mathrm{cross}}\) yields notable improvements across several critical metrics, including in-domain retrieval on DOCCI (T@1: +0.66) and DCI (I@1: +0.70), as well as cross-domain retrieval (DOCCI \(\to\) DCI T@1: +2.35). Notably, the foreground-background discriminability ratio (\(R_{\mathrm{fg}}\)) on DOCCI drops sharply from 2.08 to 1.28 without this suppression. This confirms that without explicit regularization, the model struggles to separate foreground and background, resulting in heavily entangled representations.

Furthermore, we conduct a fine-grained ablation across the 9 visual element categories defined in Sec.~\ref{sec:element}. As presented in Tab.~\ref{tab:ablation_cross_element}, incorporating \(\mathcal{L}_{\mathrm{cross}}\) brings consistent performance gains across all element types on both DOCCI T@1 and I@1 metrics. Whether for fundamental attributes (e.g., Count, Color, Size) or complex semantic elements (e.g., OCR, Spatial relations), the full model consistently outperforms the variant without cross-view suppression, without any performance degradation.

Together with the qualitative Grad-CAM visualizations presented in Sec.~\ref{sec:more_gradcam}, these quantitative results collectively demonstrate the effectiveness of our cross-view suppression. It effectively penalizes excessive foreground-background similarity, thereby enhancing discriminability and preventing semantic entanglement. Ultimately, this mechanism plays a crucial role in facilitating a more robust and comprehensive scene understanding capability for FBD-CLIP.

\subsection{Qualitative Decomposition Results}
Fig.~\ref{fig:decomp_samples} presents representative examples of our collaborative decomposition on both DOCCI and DCI datasets. For each sample, we show the original image with its caption, the foreground and background visual views, and the corresponding foreground and background textual descriptions.

Fig.~\ref{fig:decomp_samples} (a) illustrates the visual decomposition results. The foreground view is obtained by cropping the foreground region using the mask from RMBG-2.0, providing a localized perspective centered on the main object while eliminating surrounding context. The background view is constructed by preserving the original background while applying a Gaussian blur to the foreground region. This design retains coarse spatial occupancy and low-level statistics of the foreground, suppressing fine-grained object identity while maintaining a natural visual structure that avoids the domain shift introduced by hard masking.

Fig.~\ref{fig:decomp_samples} (b) demonstrates the partition of foreground and background descriptions, the MLLM further reorganizes the extracted content to produce coherent and well-structured textual views. For instance, in the fourth example, the final foreground caption reads: \textit{"A smartphone is being held up in front of the laptop. The phone is black with rounded corners... With the text on the phone, the information may be ..."}, which has been refined beyond a simple concatenation of extracted clauses. This highlights a key advantage of using an MLLM for textual decomposition: compared to directly matching each clause with foreground/background image embeddings via CLIP similarity, the MLLM performs additional restructuring and refinement, resulting in more informative and structurally coherent descriptions. At the same time, since we strictly constrain the MLLM to only use information present in the original caption and prohibit the introduction of new content, hallucination is effectively minimized, ensuring the decomposed text remains faithful to the original description.

\begin{figure*}[t]
\centering
\includegraphics[width=\textwidth]{Figures/figure7_supp.jpg}
\caption{Illustrative examples of decomposition failures. (a) Visual-side failures: RMBG-2.0 fails to extract a valid foreground mask when the image is purely textural (e.g., a patterned floor) or captured under extremely low lighting conditions. (b) Textual-side failures: the MLLM cannot partition the caption into foreground and background descriptions when the caption either completely omits background context or is incomplete and lacks sufficient semantic structure.}
\label{fig:failure_cases}
\end{figure*}

\subsection{Failure Cases}

As noted in the main paper, approximately 2\% of samples in both DOCCI and DCI fail the decomposition process. These failures originate from either the visual side, where RMBG-2.0 fails to extract a valid foreground mask, or the textual side, where the MLLM cannot partition the caption into meaningful foreground and background descriptions. Below we show representative examples of both types of failures.

Fig.~\ref{fig:failure_cases} (a) illustrates visual-side failures. In some cases, the image consists purely of texture—such as a blank wall or a patterned floor—where there is inherently no distinguishable foreground object for RMBG-2.0 to segment. In other cases, the image is captured under extremely low lighting conditions, where the lack of contrast and detail causes the segmentation model to fail. In both scenarios, no valid foreground mask can be produced, making the construction of meaningful foreground and background views impossible.

Fig.~\ref{fig:failure_cases} (b) demonstrates textual-side failures. In certain cases, although the image does contain a clear foreground object, the caption describes only the foreground and entirely omits background context, leaving no content for the MLLM to extract as a background description. In other cases, the caption itself is incomplete or fragmentary due to poor annotation quality, lacking sufficient semantic structure for the MLLM to perform a meaningful split. Under such circumstances, the MLLM generates one side that is effectively empty.

Despite these occasional failures, they account for only a small fraction of the total samples and do not affect the overall performance of our method. For these samples, we simply fall back to standard contrastive learning with only the original alignment loss \(\mathcal{L}_{\mathrm{org}}\). We also note that handling such extreme cases more gracefully remains a promising direction for future work to further improve the robustness of FBD-CLIP.


\end{document}